%% file: main.tex
\documentclass{article}
\usepackage[preprint]{neurips_2026}
\usepackage[T1]{fontenc}
\usepackage{amsmath,amssymb,booktabs,graphicx,microtype,xcolor}
\usepackage{hyperref}
\definecolor{ink}{HTML}{224F70}
\definecolor{appred}{HTML}{A1292A}
\newcommand{\appref}[1]{\hyperref[#1]{\textcolor{appred}{Appendix~\ref*{#1}}}}
\hypersetup{colorlinks=true,linkcolor=ink,citecolor=ink,urlcolor=ink,
pdftitle={Mild Joint Perturbations of Attention Keys for Sequence Regression},
pdfauthor={Shaoqi Wang, Siwei Lou, Dali Gao, Yuelin Yang, Chunjie Yang}}
\newcommand{\E}{\mathbb{E}}
\newcommand{\R}{\mathbb{R}}
\newcommand{\Var}{\operatorname{Var}}
\newcommand{\diag}{\operatorname{diag}}
\newcommand{\KL}{\operatorname{KL}}
\title{Mild Joint Perturbations of Attention Keys\\ for Sequence Regression}
\author{%
  Shaoqi Wang \quad Siwei Lou \quad Dali Gao \quad Yuelin Yang \quad Chunjie Yang \\
  Zhejiang University
}
\date{}
\begin{document}
\raggedbottom
\maketitle
\begin{abstract}
When several observations in a sequence convey much the same information, the response alone gives little guidance on how to weight them. We use this freedom to regularize a Transformer by making mild joint perturbations to its attention keys. Each time the model encounters a sequence, we draw a function from a Gaussian process to vary the keys of similar observations together. The queries then weight the same values differently, while squared error penalizes variation in the prediction. In fitted models, joint perturbations redistribute less attention than independent perturbations of the same marginal variance, yet have a greater effect on the weighted average of the values. Training under these variations improves generalization even when we discard the Gaussian process after fitting. For perturbations centered at zero, this leaves an ordinary Transformer whose test mean squared error is 3.34\% lower on average than that of the same architecture trained without perturbations. All five tasks improve after averaging over matched depths.
\end{abstract}

\section{Introduction}
Suppose a pattern that precedes a response occurs several times in the recorded history. A regressor that relies on the last occurrence may fit the observations just as well as one that gives some weight to each occurrence. The two estimates can differ appreciably on a new history, particularly if the last occurrence is less distinct. A single response can tell us quite precisely what to predict while leaving open how to combine the evidence.

Data augmentation exploits such ambiguities by varying an input while keeping its target fixed. In doing so we express a judgment about which changes a predictor ought to tolerate. For a time series, even a slight shift in the timing of an event may alter the response we wish to estimate. Attention offers another possibility. We can hold the history fixed and vary how the model consults it.

In a Transformer, a query assigns weights to a collection of values by comparing itself with their keys \citep{vaswani}. Varying the keys from one presentation of a history to the next therefore allows the model to predict from different combinations of the same values. The effect of such a change depends on where the weight goes. An exchange of weight between two copies of the same value, however large, leaves their contribution unchanged.

Consider again the recurring pattern. Perturbing each key independently can alter the competition among occurrences while leaving their combined weight nearly unchanged. A small change to the function that assigns keys can instead act on several occurrences together, varying the weight of the pattern as a whole.

We implement this idea as \emph{key-perturbed Gaussian process attention} (KGPA) by drawing a zero-mean function from a Gaussian process (GP) and adding it to the input of the key projection. Its covariance depends on the learned representations, so that two observations far apart in time can receive similar corrections. Since each draw is judged against the same response, squared error penalizes variation in the prediction while leaving attention free to vary.

In the fitted models, breaking the dependence between positions while keeping the same distribution at each key causes a larger redistribution of attention. The leading key also changes more often. Yet the weighted average moves less. Under joint perturbations the observations gaining weight and those losing it have more distinct average values, so a smaller transfer has a larger effect.

The improvement in prediction could come from averaging many such readings of a history at test time, or from what the model learns during training. Because KGPA centers its perturbations at zero, removing the GP after fitting restores the ordinary Transformer at every layer. Across three process estimation and two forecasting tasks, nearly the entire reduction in test error survives. Adding a learned mean shift to the GP gives no further improvement on average, and learning only a deterministic correction to the keys fails to improve over the backbone.

\section{Related work}
The freedom to redistribute attention has been studied in connection with the interpretation of a prediction. In text classification, \citet{jain} found that quite different attention distributions can give similar predictions. \citet{brunner} traced one source of this ambiguity to the null space of the value matrix. Even in the short histories considered here, a head with 32 visible positions and 16 value coordinates imposes at most 17 linear constraints if we hold the weighted average and the sum of the weights fixed. At an interior attention row this leaves at least 15 independent directions of change. The keys and queries determine which changes a given head can realize.

For regularization, the question is which variations to encourage. Tangent propagation penalizes derivatives along prescribed transformations \citep{tangent}, whereas virtual adversarial training seeks the directions in which an input perturbation most affects the predictive distribution \citep{vat}. The choice extends to representations within a network. Manifold Mixup, for example, interpolates hidden states along with their targets \citep{manifold}. In attention we can vary the comparisons between hidden states while retaining the observed history and response.

Averaging the loss over Gaussian perturbations can induce a penalty on the fitted function \citep{bishop,camuto}. When many hidden units are perturbed \citep{dropout,kingma}, their joint distribution determines which changes the network encounters together. Recurrent dropout can share a mask over time \citep{galrnn}, and DropBlock removes contiguous regions of a feature map \citep{dropblock}. Our perturbations couple positions according to the similarity of their representations. An explicit agreement penalty, as in R-Drop \citep{rdrop}, encourages different draws to give similar predictions. For squared error a variance penalty already arises from averaging the loss.

Intervening at different points in attention gives different kinds of variation. Mixing a row with a uniform distribution shrinks the gaps between weights while preserving their order for mixing fractions below one \citep{relaxed}. DropKey masks selected keys before normalization \citep{dropkey}. A continuous perturbation of the keys can reverse their order while retaining every visible position. Bayesian attention modules normalize positive random variables to generate weights \citep{fan}. The Monte Carlo Transformer introduces Gaussian noise into queries, keys, values and attention outputs in a state-space model \citep{smc}. Perturbing only the keys lets all queries encounter the same change in the matching rule.

A GP provides a distribution over such rules through its covariance function \citep{gpml}. Evaluating the kernel on learned representations relates our construction to deep kernel learning \citep{dkl}, and successive layers compose random functions as in deep GPs \citep{salimbeni}. Several authors use GPs to model the aggregation of values itself. SGPA and KEP-SVGP use sparse GP constructions \citep{sgpa,kep}, CGPT couples query and key processes through a reference process \citep{cgpt}, and RFF-GPA uses random features for conditional GP attention \citep{rffgpa}. In KGPA the kernel determines how a change in the key map at one observation extends to others. Ordinary dot products and softmax determine the weights.

\begin{figure}[!t]
\centering
\includegraphics[width=\linewidth]{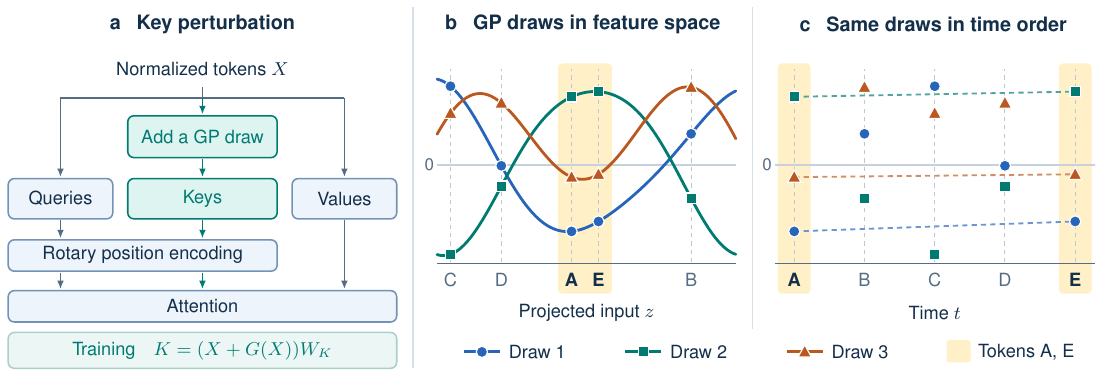}
\caption{\textbf{A shared change to the key map.} (a) Only the input to the key projection receives the correction $G(X)$. (b) Three illustrative draws in one channel, evaluated at five points along a line in the projected space. (c) The same points in time order. Dashed lines join the corrections at A and E. These two observations are far apart in time but close in the projected space and receive similar corrections in each draw.}
\label{fig:method}
\end{figure}

\input{sections/method}
\input{sections/results}
\clearpage
\bibliographystyle{plainnat}
\bibliography{references}
\clearpage
\appendix
\input{sections/appendix}
\end{document}

%% file: sections/method.tex
\section{Joint perturbations of attention keys}
\label{sec:method}
\subsection{A random key map}
We predict a scalar response $y$ from a history $U\in\R^{S\times p}$ by embedding each observation linearly at width $d$. In a block with input $H\in\R^{S\times d}$, let $X=\mathrm{RMSNorm}(H)$ with rows $x_t\in\R^{1\times d}$. Each head of width $d_h$ uses its own projections of a common input and a common perturbation $G(X)$ (Figure~\ref{fig:method}),
\begin{equation}
 Q=XW_Q,\qquad K=\big(X+G(X)\big)W_K,\qquad V=XW_V .
 \label{eq:block}
\end{equation}
After rotary encoding \citep{rope} the head returns $\mathrm{softmax}_{\rm causal}(\widetilde Q\widetilde K^\top/\sqrt{d_h})V$. We gate the concatenated heads elementwise by $\sigma(XW_g)$, $W_g\in\R^{d\times d}$, and project into the residual stream. A pre-normalized SwiGLU sublayer follows. The readout pools the final states (Appendix~\ref{app:data}).

Each channel $c$ of the correction is a random function evaluated throughout the window,
\begin{equation}
 G(X)_{:,c}=\big(g_c(x_1),\ldots,g_c(x_S)\big)^\top
 \sim\mathcal N\!\left(m_c(X),\Sigma_c(X)\right).
 \label{eq:joint}
\end{equation}
The channels are conditionally independent given $X$, and we draw fresh functions independently across windows, blocks and paths. With the block input held fixed, a draw changes only the keys. The queries, values and gate may still depend on perturbations in earlier blocks through $H$.

KGPA fixes $m_c\equiv0$, so its conditional mean key map is exactly that of the ordinary Transformer. To separate the effect of random perturbations from that of a learned shift, we also fit an uncentered variant, \emph{KGPA+mean}, that learns both $m_c$ and $\Sigma_c$.

\subsection{Relative attention weights and the training objective}
\label{sec:covariance}
Write $g_c(x_t)=\phi_t^\top\theta_c$, where $\phi_t\in\R^{2J\times 1}$ is a feature vector of the projected token and $\theta_c$ has mean $\bar\theta_c$ and covariance $V_c$ (Section~\ref{sec:sample}). For two positions $j,k$,
\begin{equation}
 [m_c(X)]_j=\phi_j^\top\bar\theta_c,\qquad
 [\Sigma_c(X)]_{jk}=\phi_j^\top V_c\,\phi_k .
 \label{eq:pair}
\end{equation}
The variance of the difference between two corrections is $(\phi_j-\phi_k)^\top V_c(\phi_j-\phi_k)$. It vanishes for identical features and is small for nearby features, as illustrated by A and E in Figure~\ref{fig:method}. The first block compares individual observations. In deeper blocks the same reading may have different features in different histories.

Consider the attention weights $a_{ij}$ and $a_{ik}$ before dropout for a query $i$ and two visible keys $j,k\le i$. Write $\Delta$ for the change from $G=0$ and $\Delta\widetilde k_j=\mathrm{RoPE}_j(G(X)_{j,:}W_K)$. The softmax normalizer cancels in the ratio, giving
\begin{equation}
 \Delta\log\frac{a_{ij}}{a_{ik}}
 =\frac{\widetilde q_i(\Delta\widetilde k_j-\Delta\widetilde k_k)^\top}{\sqrt{d_h}}
 =\delta s_{ij}-\delta s_{ik} .
 \label{eq:contrast}
\end{equation}
Here $\delta s_{ij}$ is the change in the score of key $j$. Rotary encoding can turn equal corrections into different score shifts. For fixed marginal distributions, a positive covariance between the shifts reduces the variance of their difference.

Since the scores are affine in $G$ at fixed $X$, Eq.~\eqref{eq:contrast} also identifies the attention row $a^\mu$ obtained by substituting the mean correction for a draw. Its log ratios equal the expected log ratios of the sampled rows. Normalizing over visible keys gives
\begin{equation}
 a^\mu_{ij}=\frac{\exp\{\E[\log a_{ij}\mid X]\}}
 {\sum_{k\le i}\exp\{\E[\log a_{ik}\mid X]\}} .
 \label{eq:geometric}
\end{equation}
For KGPA the ordinary attention row is thus the normalized geometric mean of the sampled rows. This identity is local to a head at fixed input. The arithmetic mean of the predictions involves all subsequent nonlinear operations.

During fitting the same target $y$ supervises every prediction $f_\omega(U)$ obtained by drawing the random functions $\omega$. The expected squared error for this history is
\begin{equation}
 \E_\omega[(f_\omega(U)-y)^2]
 =\big(\E_\omega f_\omega(U)-y\big)^2+\Var_\omega f_\omega(U).
 \label{eq:loss}
\end{equation}
Resampling when a history recurs gives an unbiased estimate of this risk. The second term penalizes changes in attention only insofar as they affect the prediction. We differentiate through the draw.

\subsection{Sampling an entire window in feature space}
\label{sec:sample}
A single set of random Fourier coefficients defines a function at every position in the window. We use the same feature basis \citep{rahimi} for the GP prior and for conditioning on inducing variables \citep{titsias,hensman,wilson}.

For the projected inputs $z_t=x_t W_z$ with $W_z\in\R^{d\times r}$ and $r=16$, each layer draws $J=64$ standard Gaussian frequencies independently at initialization. Collecting them as the columns of a fixed matrix $\Omega\in\R^{r\times J}$ gives the features
\begin{equation}
 \phi_t^\top=\sqrt{\alpha/J}
 \left[\cos(z_t\Omega/\ell),\,\sin(z_t\Omega/\ell)\right].
 \label{eq:features}
\end{equation}
The inner product approximates the radial basis function kernel $\alpha\exp(-\|z-z'\|^2/(2\ell^2))$. Both the variance $\alpha$ and length scale $\ell$ are trainable. Write $\Phi\in\R^{S\times 2J}$ for the matrix with rows $\phi_t^\top$ and $Z\in\R^{M\times 2J}$ for the features of $M=16$ learned inducing locations in the projected space.

We whiten the inducing values using a lower triangular factor $C$ and the corresponding matrix $B$,
\begin{equation}
 CC^\top=ZZ^\top+\delta I_M,\qquad B=C^{-1}Z,\qquad \delta=10^{-4}.
 \label{eq:factor}
\end{equation}
For channel $c$ write $u=u_c\in\R^M$ and $s=s_c\in\R^M_{>0}$ for the mean and standard deviations of the diagonal Gaussian over whitened inducing values. KGPA fixes $u=0$, whereas KGPA+mean learns $u$. Draw independent standard Gaussian vectors $w\in\R^{2J}$ and $\eta,\epsilon\in\R^M$. The prior coefficients $w$ imply whitened values $b=Bw+\sqrt{\delta}\,C^{-1}\eta$. To substitute a sample from the learned distribution, update the coefficients once,
\begin{equation}
 \theta=w+B^\top\big(u+s\odot\epsilon-b\big),\qquad
 G(X)_{:,c}=\Phi\theta.
 \label{eq:sample}
\end{equation}
The prior draw $w$ is shared between the leading term and $b$. Collecting the coefficients across channels gives $G(X)=\Phi\Theta$. In Eq.~\eqref{eq:pair}, $\bar\theta_c=B^\top u$ and $V_c=I_{2J}+B^\top(\diag(s^2)-I_M)B$. Writing $T=\Phi B^\top$ gives
\begin{equation}
 m_c(X)=Tu_c,\qquad
 \Sigma_c(X)=\Phi\Phi^\top+T\big(\diag(s_c^2)-I_M\big)T^\top.
 \label{eq:cov}
\end{equation}
For $u_c=0$ and $s_c=\mathbf{1}_M$ the correction has the same law as $\Phi w_c$, so the inducing solve can be omitted in this special case. The covariance still depends on the learned projection, length scale and variance.

The channels have separate $u_c,s_c$ and independent draws of $w_c,\eta_c,\epsilon_c$, but share $\Phi,C,B,T$. In particular, a single order-16 factorization suffices for all windows in the batch. At fixed $d$, $J$ and $M$ the GP adds a cost linear in $S$ to the quadratic cost of attention (Appendix~\ref{app:math}).

We minimize the training average of Eq.~\eqref{eq:loss} plus $10^{-3}\KL/N$ for $N$ windows, summing the inducing divergence over channels and blocks. At test time we either average predictions over draws or use $Tu_c$ in each layer for deterministic prediction, which in KGPA reduces to omitting the GP.

%% file: sections/results.tex
\clearpage
\section{How joint perturbations redistribute attention}
\label{sec:results}
Transferring a fraction $\epsilon$ of the attention from key $j$ to key $k$ changes the head output by $\epsilon(v_k-v_j)$. When the leading two keys are nearly tied, even a small transfer can reverse their order. Its effect on the output depends on how different their values are.

\input{tables/data}

On each task in Table~\ref{tab:data} we fit models of three, four and five blocks with five seeds each. The backbone has width 128 and eight heads. We perturb the keys in every block. Splits are chronological except on IndPenSim, where we hold out entire fermentation batches (Appendix~\ref{app:data}).

\subsection{Changes in the weights and in the head output}
\label{sec:changes}
At each of the 75 KGPA checkpoints we fix the block inputs on 64 validation windows. For the last query in each head, we compare the ordinary row $a$ with the row $a'$ under a joint GP draw. We then repeat the comparison with independent draws from the same marginals, holding the queries and values fixed (Appendix~\ref{app:single}).

\begin{figure}[!ht]
\centering
\includegraphics[width=\linewidth]{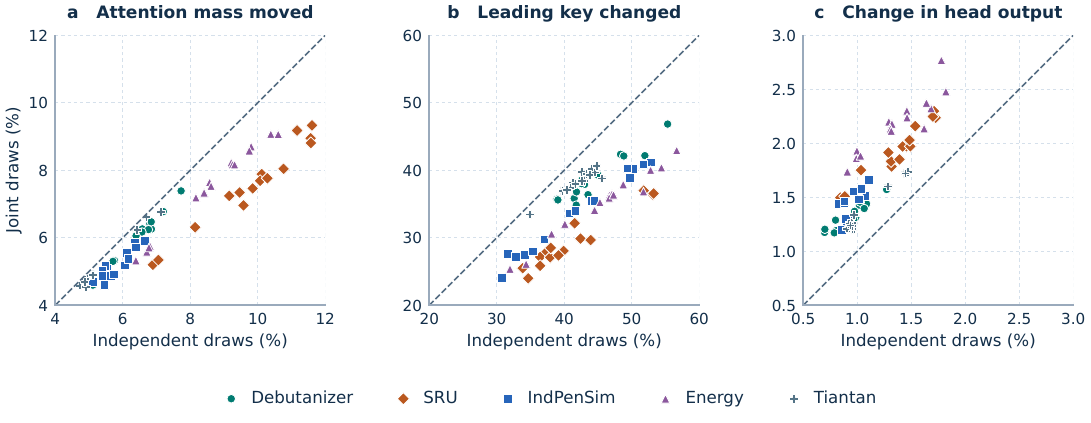}
\caption{\textbf{Less weight moves, but the head output changes more.} Each point compares joint and independent draws at one fitted model. Panels show (a) total variation from the original row, (b) the frequency of a change in the leading key and (c) the change in the weighted average as a fraction of the diameter of the values. All 75 points lie below the diagonal in a and b and above it in c.}
\label{fig:attention}
\end{figure}

A joint draw moves 6.26\% of the attention mass on average, yet changes the leading key 35.10\% of the time. The gap between the two largest original weights averages 0.87 percentage points when the leader changes and 3.93 when it stays the same. Independent draws move more mass (7.18\%) and change the leader more often (43.20\%).

The ordering reverses for the head output. Write $o=\sum_j a_jv_j$ and $o'=\sum_j a'_jv_j$, and let $D=\max_{j,k}\|v_j-v_k\|_2$ denote the diameter of the values in a head. The mean displacement $\|o'-o\|_2/D$ is 1.65\% for joint draws and 1.14\% for independent draws. All 75 checkpoints exhibit this reversal (Figure~\ref{fig:attention}). Even when the leader changes, the mean displacement under joint draws is only 1.75\% of $D$.

\clearpage
\subsection{Where the weight moves}
\label{sec:fitted}
A redistribution of attention partitions the observations into those gaining weight and those losing it. Write $\tau=\frac12\sum_j|a'_j-a_j|$ for the mass transferred. For $\tau>0$, let $\bar v_+$ and $\bar v_-$ be the averages of the values in the two groups, weighted by the absolute changes in attention. Then
\begin{equation}
 o'-o=\tau(\bar v_+-\bar v_-),\qquad
 \frac{\|o'-o\|_2}{D}=\tau\,\frac{\|\bar v_+-\bar v_-\|_2}{D}.
 \label{eq:transfer}
\end{equation}
The ratio of mean normalized displacement to mean mass transferred therefore gives the separation of the two averages in units of $D$, weighted by the mass transferred. This separation is 0.263 for joint draws and 0.158 for independent draws. The difference more than offsets the smaller amount of weight transferred under joint sampling.

\begin{figure}[!ht]
\centering
\includegraphics[width=\linewidth]{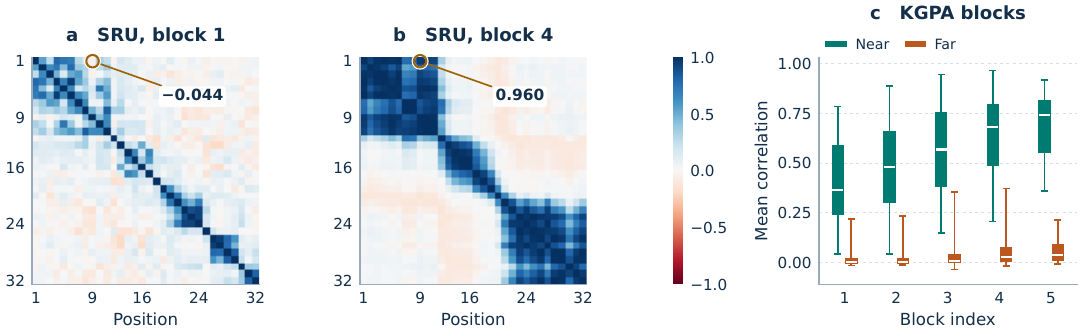}
\caption{\textbf{Dependence across positions in KGPA.} (a,b) Correlations from $\Sigma_c(X)$ for one SRU window and channel. Circles mark positions 1 and 9 in both blocks. (c) Near and Far are the closest and most distant quarters of pairs by Euclidean distance $\|z_j-z_k\|$ in each window. Boxes, white lines and whiskers show quartiles, medians and ranges across blocks.}
\label{fig:fitted}
\end{figure}

Which observations move together can change with depth. For example, positions 1 and 9 in the SRU window in Figure~\ref{fig:fitted} are eight steps apart throughout the network. The correlation of their corrections in the channel shown rises from $-0.044$ in the first block to $0.960$ in the fourth. Across all 300 KGPA blocks the mean correlation is 0.528 for the nearest quarter of pairs in the projected space and 0.031 for the most distant quarter.

The distinction persists after key projection and rotary encoding. For the last query we divide the variance of $\log(a_{ij}/a_{ik})$ under joint sampling by its variance under independent sampling at the same marginals (Eq.~\eqref{eq:contrast}). Averaged over blocks, the ratio is 0.626 for nearby pairs and 0.983 for distant pairs, with the same ordering in every block (Appendix~\ref{app:single}). Thus the relative weights of nearby representations are more stable, while those of distant representations retain nearly all their variation.

Linearizing the head output around the ordinary weights explains why stabilizing nearby pairs increases output variation: since $\partial o/\partial s_j=a_j(v_j-o)$, positively correlated score shifts reinforce one another whenever two observations lie on the same side of $o$ (\appref{app:math}). Across all 300 KGPA blocks, dependence increases the mean squared linearized displacement at fixed marginal variances, and the nearest quarter of projected pairs accounts for 95.3\% of that net increase. Moving similar observations together preserves much of the balance within a group while varying its contribution as a whole.

\clearpage
\section{Generalization under joint key perturbations}
\label{sec:accuracy}
\subsection{Prediction after removing the perturbation}
\label{sec:single}
The local changes in Figure~\ref{fig:attention} take place whenever we sample the keys. To see whether they leave a lasting effect on the predictor, we compare two Transformers with identical architecture at test time. One uses ordinary keys throughout. The other is trained with KGPA and has its GP removed before prediction.

Within each task we match the batch size, updates per epoch and stopping rule. For the GP models we select the checkpoint by the mean squared error (MSE) of a 64-path validation average (Supplementary Data S1). Let $E_{m,d,L}$ be the five-seed mean test MSE of model $m$ on task $d$ at depth $L$. We measure the reduction relative to a reference model $b$ at the same depth by
\begin{equation}
 G_{d,L}(m,b)=100\big(1-E_{m,d,L}/E_{b,d,L}\big).
 \label{eq:gain}
\end{equation}
All models predict the same test endpoints in original units. We average reductions over three depths for each task and over all 15 settings for the overall comparison, treating mean absolute error (MAE) in the same way.

\begin{figure}[!ht]
\centering
\includegraphics[width=\linewidth]{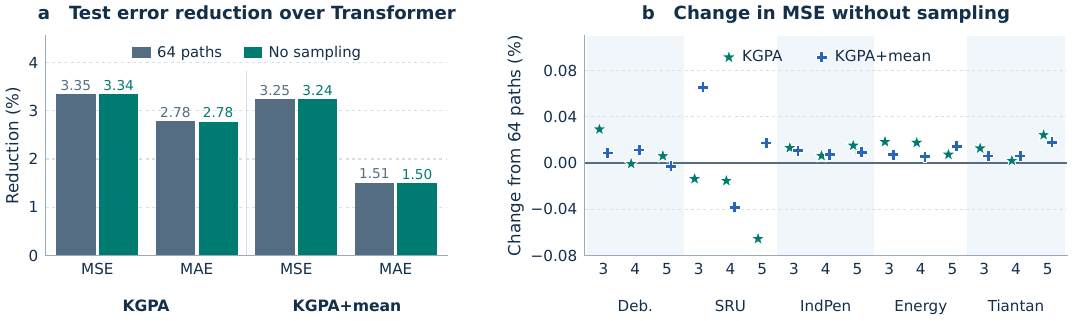}
\caption{\textbf{Prediction with and without sampling.}
(a) We compare a fresh 64-path test average with deterministic prediction at the same weights. KGPA uses only the backbone without the GP. KGPA+mean retains the learned GP mean.
(b) Positive changes indicate higher five-seed MSE without sampling.}

\label{fig:single}
\end{figure}

With the GP removed, the Transformer trained under KGPA has 3.344\% lower test MSE on average than the Transformer trained with ordinary keys. Averaging predictions over fresh draws at the same checkpoints gives a reduction of 3.348\% (Figure~\ref{fig:single}). For KGPA+mean, which retains its learned mean correction, switching to deterministic prediction makes a similarly small difference. In every setting the five-seed MSE changes by less than 0.07\% for either model.

\input{tables/benchmark}

The two smallest datasets, Debutanizer and SRU, show the largest gains. Both variants improve on all five tasks after averaging over depths, with or without sampling (Table~\ref{tab:benchmark}). Removing the GP from KGPA changes each task's gain by less than 0.04 percentage points. Tables~\ref{tab:paired}, \ref{tab:sampled} and~\ref{tab:single} give the per-depth results.

\clearpage
\subsection{Separating the mean correction from the perturbation}
\label{sec:ablation}
Using the GP mean throughout fitting has quite a different effect from substituting it after fitting. Although the mean-only model has as many parameters as KGPA+mean, it raises MSE by 1.05\% over the backbone (Table~\ref{tab:structure}). With both models using the mean correction at test time, KGPA+mean lowers MSE by 4.20\% relative to this control.

\input{tables/structure}

To examine dependence, we first replace the joint perturbation in KGPA with independent noise of variance 0.03. KGPA lowers MSE by 3.75\% relative to this control. Its median marginal variance is 0.093, however, so the comparison also changes the scale.

We therefore fit an independent GP that learns the mean and marginal variances in the same Fourier basis as KGPA+mean. It lowers MSE by 0.90\% over the backbone. Joint sampling in KGPA+mean gives a further 2.35\% reduction and wins in 11 of 15 settings, while MAE favors the independent model by 0.08\%. Each model learns its own marginals, whereas Figure~\ref{fig:attention} holds them fixed. Figure~\ref{fig:paired} in \appref{app:errors} gives the paired comparisons.

\subsection{Comparison with other regressors}
\label{sec:other}
We rank the five-seed errors of 17 regressors within settings and average the ranks (Table~\ref{tab:family}). These include activation and weight sampling \citep{gal,blundell}, a five-member ensemble \citep{ensemble}, Gaussian and quantile heads, and a GP on the final features (DKL). The four GP attention models use the same width, depth, SwiGLU and readout with sinusoidal positions in place of rotary encoding.

\input{tables/family}
\clearpage
CGPT has the best mean MSE rank, followed by RFF-GPA and Deep Ensemble. KGPA+mean and KGPA rank fourth and fifth, leading the models that use a single dot-product Transformer. The average ranks conceal considerable differences in how the models perform from one task to another.

\begin{figure}[!ht]
\centering
\includegraphics[width=\linewidth]{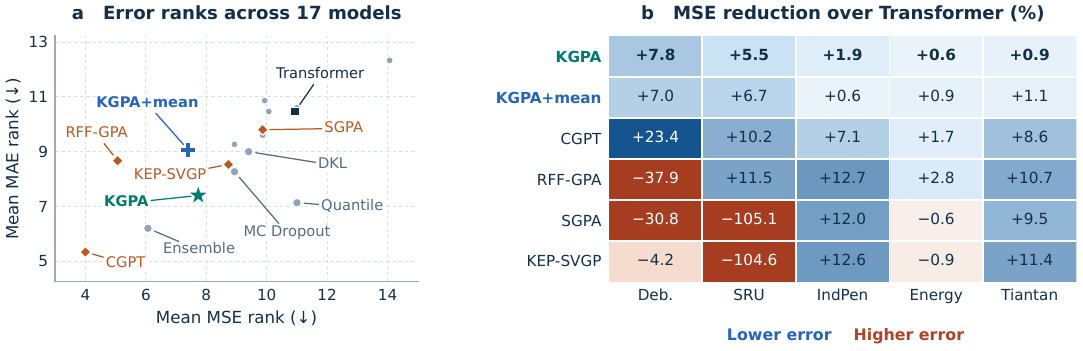}
\caption{\textbf{Test error ranks and gains across tasks.}
(a) Each point gives mean ranks across 15 task--depth pairs. Lower ranks are better.
The star and cross denote KGPA and KGPA+mean. Diamonds denote GP attention models.
(b) Each cell averages the MSE reduction over the Transformer at three matched depths. Blue indicates lower error. Colors saturate at $\pm22\%$. Deb. and IndPen denote Debutanizer and IndPenSim.}
\label{fig:comparison}
\end{figure}

On Debutanizer, for example, CGPT lowers MSE by 23.4\% and RFF-GPA raises it by 37.9\%, although the latter improves on all four remaining tasks (Figure~\ref{fig:comparison}). A comparison across the individual depths shows how much of the variation in these averages comes from a few large changes in error.

\begin{figure}[!ht]
\centering
\includegraphics[width=\linewidth]{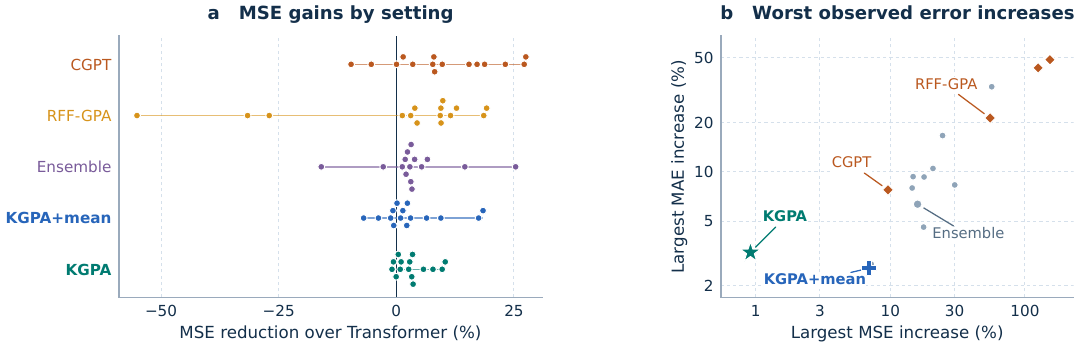}
\caption{\textbf{Variation across settings.}
(a) Each of the five leading models by mean MSE rank has one point per setting. Horizontal lines span the observed reductions.
(b) For each of the 16 alternatives to the Transformer, the axes give the largest observed increases in MSE and MAE over the backbone. The two maxima may occur in different settings.}
\label{fig:downside}
\end{figure}

Among the 16 alternatives to the Transformer, KGPA has the smallest spread of MSE reductions across the 15 settings, with a sample standard deviation of 3.61 percentage points (Figure~\ref{fig:downside}). Its largest MSE increase is 0.91\% with sampling and 0.92\% without the GP. CGPT achieves a larger average reduction of 10.20\%, with a standard deviation of 11.27 points and a largest increase of 9.61\%. \appref{app:models} gives the full comparison and distributional scores.

This consistency also appears when we vary the common depth. Even the least favorable choice of a shared depth on each task leaves KGPA a 1.37\% average MSE reduction. When each model selects its own depth by validation MSE, KGPA+mean improves on all five tasks by 5.06\% on average, whereas KGPA improves on four: on Debutanizer it wins at each matched depth, but its selected three-layer model loses to the five-layer Transformer (\appref{app:errors}).

\clearpage
\begin{figure}[!ht]
\centering
\includegraphics[width=\linewidth]{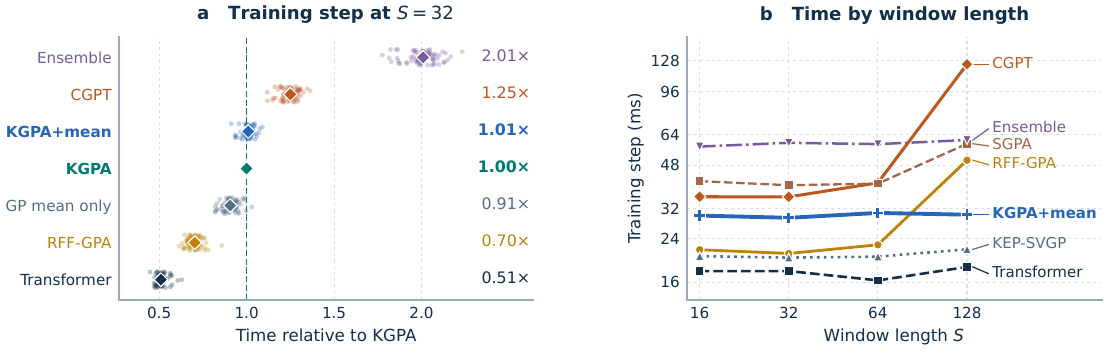}
\caption{\textbf{Training time per step.} (a) Points compare checkpoints matched by task, depth and seed. Diamonds mark the medians of 75 ratios to KGPA. (b) Two-layer models on Energy and Tiantan, with both axes on logarithmic scales; the key-perturbation curve times KGPA+mean, which shares the same $16\times16$ block factorization as KGPA. Both panels time the training computation alone, excluding validation, testing and checkpointing (Appendix~\ref{app:seq}).}
\label{fig:efficiency}
\end{figure}

We time the training step at fixed weights on two GPUs (Figure~\ref{fig:efficiency}). At length 32, CGPT and Deep Ensemble take longer than KGPA in every one of the 75 matched comparisons, with median time ratios of $1.25\times$ and $2.01\times$. RFF-GPA is faster in every pair, taking $0.70\times$ as long in the median. A step of KGPA takes $1.96\times$ as long as a step of the ordinary Transformer ($1.98\times$ for KGPA+mean).

The comparison with RFF-GPA changes as the history grows. In a separate two-layer study, RFF-GPA is faster at lengths 16, 32 and 64, while KGPA+mean takes between 29.25 and 30.62\,ms per step across all four lengths. Like KGPA, its GP factors a single matrix of order 16 per block. Our causal implementations of CGPT and RFF-GPA factor matrices over the history. At length 128 they take $4.11\times$ and $1.67\times$ as long per step as KGPA+mean, respectively.

\section{Conclusion}
\label{sec:conclusion}
We have presented KGPA, a regularization method for sequence regression that applies zero-mean Gaussian process perturbations to the inputs of the key projections while keeping ordinary dot-product attention intact. Coupling key perturbations across similar representations stabilizes relative weights within groups of nearby observations while shifting weight more coherently between distinct values. Because the perturbations are centered at zero, discarding the Gaussian process after training restores an ordinary Transformer with no inference overhead. Across five process estimation and forecasting tasks, this deterministic Transformer retains nearly the entire 3.35\% average reduction in test MSE achieved with Monte Carlo sampling, outperforming deterministic mean corrections and independent key noise while showing smaller worst-case degradation across settings than competing stochastic and GP attention regressors.

\paragraph{Limitations.}
Several directions remain open for further exploration. First, our accuracy comparisons focus on histories of length 32 on a single split per task, whereas longer windows are studied here only for training-step scaling; evaluating accuracy on long-horizon forecasting and broader sequence modeling tasks is a natural next step. Second, conditioning on inducing variables alters the learned feature kernel only slightly in fitted blocks (\appref{app:single}), suggesting that simpler random-feature priors without inducing solves could be explored as a lighter regularizer. Finally, extending representation-coupled key perturbations beyond scalar squared-error regression to multi-horizon or non-Gaussian objectives remains for future work.

%% file: tables/data.tex
\begin{table}[!ht]
\caption{\textbf{Evaluation tasks.} Each window contains 32 observations of $p$ features and has one scalar target. Counts are windows per split. Consecutive windows may overlap.}
\label{tab:data}
\centering\small\setlength{\tabcolsep}{4pt}
\begin{tabular*}{\linewidth}{@{\extracolsep{\fill}}llrrrr@{}}
\toprule
Task & Target and horizon & $p$ & Train & Validation & Test \\
\midrule
Debutanizer & Bottom butane, current & 7 & 1,405 & 448 & 448 \\
SRU & First gas output, current & 5 & 6,017 & 1,985 & 1,986 \\
IndPenSim & Penicillin (g/L), current & 21 & 32,056 & 8,291 & 13,531 \\
Energy & Appliance use, one hour ahead & 26 & 11,804 & 3,910 & 3,910 \\
Tiantan & PM$_{2.5}$, six hours ahead & 90 & 16,368 & 8,562 & 8,585 \\
\bottomrule
\end{tabular*}
\end{table}

%% file: tables/benchmark.tex
\begin{table}[!ht]
\caption{\textbf{How much of the gain remains without sampling?} Left, test MSE averaged over seeds and depths, with 64 predictions per window for the GP models. Debutanizer and SRU errors are scaled by $10^3$ and $10^4$. Bold marks the lowest MSE. Right, reductions over the Transformer at matched depths, before and after replacing each draw by its mean.}
\label{tab:benchmark}
\centering\small\setlength{\tabcolsep}{2pt}
\begin{tabular*}{\linewidth}{@{\extracolsep{\fill}}lrrrrrrr@{}}
\toprule
& \multicolumn{3}{c}{Mean squared error $\downarrow$} & \multicolumn{2}{c}{KGPA gain (\%) $\uparrow$} & \multicolumn{2}{c}{KGPA+mean gain (\%) $\uparrow$} \\
\cmidrule(lr){2-4}\cmidrule(lr){5-6}\cmidrule(l){7-8}
Task & Transformer & KGPA & KGPA+mean & Sampled & No GP & Sampled & GP mean \\
\midrule
Debutanizer & 19.11 & \textbf{17.60} & 17.66 & $+7.77$ & $+7.76$ & $+7.02$ & $+7.02$ \\
SRU & 11.03 & 10.40 & \textbf{10.22} & $+5.54$ & $+5.57$ & $+6.67$ & $+6.66$ \\
IndPenSim & 10.052 & \textbf{9.856} & 9.989 & $+1.94$ & $+1.93$ & $+0.61$ & $+0.60$ \\
Energy & 6888 & 6846 & \textbf{6829} & $+0.61$ & $+0.59$ & $+0.85$ & $+0.84$ \\
Tiantan & 2780 & 2755 & \textbf{2749} & $+0.89$ & $+0.88$ & $+1.08$ & $+1.07$ \\
\midrule
Overall & -- & -- & -- & $+3.35$ & $+3.34$ & $+3.25$ & $+3.24$ \\
\bottomrule
\end{tabular*}
\end{table}

%% file: tables/structure.tex
\begin{table}[!ht]
\caption{\textbf{Mean and covariance of the key perturbation.} Each row is trained separately. Positive gains favor the row model. Wins count settings with lower MSE. Bold marks the best result.}
\label{tab:structure}
\centering\small\setlength{\tabcolsep}{2.5pt}
\begin{tabular*}{\linewidth}{@{\extracolsep{\fill}}lllrrr@{}}
\toprule
& \multicolumn{2}{c}{Correction to the key input} & \multicolumn{3}{c}{Reduction over Transformer} \\
\cmidrule(lr){2-3}\cmidrule(l){4-6}
Model & Mean & Covariance & MSE (\%) $\uparrow$ & MAE (\%) $\uparrow$ & Wins $\uparrow$ \\
\midrule
KGPA & Zero & Learned, joint & $\mathbf{+3.35}$ & $\mathbf{+2.78}$ & \textbf{12/15} \\
KGPA+mean & Learned & Learned, joint & $+3.25$ & $+1.51$ & 10/15 \\
\midrule
GP mean only & Learned & None & $-1.05$ & $-0.21$ & 8/15 \\
Fixed noise & Zero & Fixed, $0.03I$ & $-1.13$ & $+0.48$ & 9/15 \\
Independent GP & Learned & Learned, diagonal & $+0.90$ & $+1.44$ & 9/15 \\
\bottomrule
\end{tabular*}
\end{table}

%% file: tables/family.tex
\begin{table}[!ht]
\caption{\textbf{Selected results among 17 regressors.} Mean ranks, MSE reductions (Gain) and largest increases (Worst) use 15 settings. \emph{Tasks} counts positive task averages. \emph{Params} gives four-layer medians and \emph{Test} the predictions per window. The indented row reuses fitted weights. Bold and underlining mark first and second among the ranked rows shown.}
\label{tab:family}
\centering\footnotesize\setlength{\tabcolsep}{3pt}
\begin{tabular*}{\linewidth}{@{\extracolsep{\fill}}lrrrrrrr@{}}
\toprule
& Params & \multicolumn{2}{c}{Mean rank $\downarrow$} & \multicolumn{3}{c}{MSE vs. Transformer} & Test \\
\cmidrule(lr){3-4}\cmidrule(lr){5-7}
Regressor & (M) $\downarrow$ & MSE & MAE & Gain (\%) $\uparrow$ & Worst (\%) $\downarrow$ & Tasks $\uparrow$ & Count $\downarrow$ \\
\midrule
Transformer & 0.877 & 10.93 & 10.47 & -- & -- & -- & 1 \\
KGPA & 0.894 & 7.73 & 7.40 & $+3.35$ & \textbf{0.91} & 5/5 & 64 \\
\quad without GP & 0.877 & -- & -- & $+3.34$ & 0.92 & 5/5 & 1 \\
KGPA+mean & 0.902 & 7.40 & 9.07 & $+3.25$ & \underline{6.94} & 5/5 & 64 \\
\midrule
MC Dropout & 0.877 & 8.93 & 8.27 & $+0.84$ & 14.76 & 3/5 & 64 \\
Bayesian & 1.752 & 11.00 & 10.60 & $-4.03$ & 24.44 & 2/5 & 64 \\
Deep Ensemble & 4.383 & 6.07 & \underline{6.20} & $\underline{+3.81}$ & 15.94 & 4/5 & 5 \\
Gaussian head & 0.877 & 14.07 & 12.33 & $-21.04$ & 56.63 & 1/5 & 1 \\
Quantile & 0.877 & 11.00 & 7.13 & $-3.74$ & 30.08 & 1/5 & 1 \\
DKL & 0.883 & 9.40 & 9.00 & $+1.88$ & 7.21 & 2/5 & 64 \\
\midrule
CGPT & 0.942 & \textbf{4.00} & \textbf{5.33} & $\mathbf{+10.20}$ & 9.61 & 5/5 & 64 \\
RFF-GPA & 0.811 & \underline{5.07} & 8.67 & $-0.05$ & 55.11 & 4/5 & 64 \\
SGPA & 1.024 & 9.87 & 9.80 & $-22.99$ & 153.44 & 2/5 & 64 \\
KEP-SVGP & 0.844 & 8.73 & 8.53 & $-17.12$ & 125.32 & 2/5 & 64 \\
\bottomrule
\end{tabular*}
\end{table}

%% file: sections/appendix.tex
\section{GP sampling, variational objective and sensitivity of a head}
\label{app:math}
\paragraph{Conditional distribution.}
For $R=2J$ features, recall the whitened prior vector $b=Bw+\sqrt{\delta}\,C^{-1}\eta$ in Eq.~\eqref{eq:sample}. Because $w\in\R^R$ and $\eta\in\R^M$ are independent standard Gaussian vectors,
\[
 \E[bb^\top]=C^{-1}(ZZ^\top+\delta I)C^{-\top}=I,
 \qquad \E[(\Phi w)b^\top]=\Phi B^\top=T .
\]
The prior draw $\Phi w$ and $b$ are jointly Gaussian. The residual $\Phi w-Tb$ is independent of $b$, has mean zero and covariance $\Phi\Phi^\top-TT^\top$. Substituting $u+s\odot\epsilon$ for the whitened inducing value gives
\[
 \Phi\theta=(\Phi w-Tb)+T(u+s\odot\epsilon).
\]
Taking the mean and covariance of the two independent terms yields Eq.~\eqref{eq:cov}. Reusing $w$ in the prior draw and in $b$ gives the cross-covariance $T$. The independent noise $\eta$ accounts for the diagonal term $\delta I$ in the inducing matrix. Both parts of the draw use the same Fourier basis, so this argument is exact for the finite feature kernel.

\paragraph{Variational parameters.}
In each block, all channels share the projection $W_z$, the kernel parameters, the frequencies and the inducing locations. The whitened distribution for channel $c$ has mean $u_c$ and standard deviations $s_c$. Its divergence to the standard normal prior is
\[
 \KL_c=\frac12\sum_{j=1}^{M}\left(u_{cj}^2+s_{cj}^2-1-2\log s_{cj}\right).
\]
Summing over channels and blocks gives the regularizer in Section~\ref{sec:sample}. This divergence places no lower bound on the kernel variance $\alpha$. Starting at 0.1, the smallest fitted $\alpha$ across blocks is 0.021 for KGPA and 0.019 for KGPA+mean at the selected checkpoints (median epoch five for both).

The correction in KGPA adds $dr+Mr+2+Md=4{,}354$ trainable parameters per block at $d=128$ and $r=M=16$. Learning the inducing means in KGPA+mean adds $Md$ parameters, for 6,402 in total. The frequencies are fixed. The median four-layer counts for the Transformer, KGPA and KGPA+mean are 0.877, 0.894 and 0.902 million.

For each window we compute the features of the normalized observations, draw $\Theta$ and form $G(X)=\Phi\Theta$. The inducing features and factorization are shared over the batch at the current weights. The perturbed branch feeds only the key projection.

\paragraph{Cost of the correction.}
For one path, projection and Fourier evaluation cost $O(Sdr+SrJ)$ and multiplying by the sampled coefficients costs $O(SJd)$. Drawing the coefficients costs $O(MJd+M^2d)$. The sequence-dependent arrays are token features and corrections, of size $O(SJ+Sd)$. The shared inducing calculation costs $O(MrJ+M^2J+M^3)$ per block. No token covariance matrix is needed in the sampler. Multiple prediction paths also repeat downstream attention and feed-forward operations.

\paragraph{Effect on the value average.}
For a fixed query and head, write $b_j=a'_j-a_j$ and $b_j^\pm=\max(\pm b_j,0)$. The two rows sum to one, so $\sum_j b_j^+=\sum_j b_j^-=\tau$. For $\tau>0$ the two averages in Eq.~\eqref{eq:transfer} are
\[
 \bar v_\pm=\tau^{-1}\sum_j b_j^\pm v_j,\qquad
 o'-o=\sum_j b_j v_j=\tau(\bar v_+-\bar v_-).
\]
Both averages are convex combinations of the same values, so their distance is at most the diameter $D$. Hence $\|o'-o\|_2\le D\tau$, also valid when $\tau=0$. This bound concerns the head before dropout, gating and output projection.

For infinitesimal perturbations, let $\mathcal J$ have rows $a_j(v_j-o)$, treating the values as row vectors, and write $C_s$ for the covariance of the score changes $\delta s$ in a KGPA head. The normalized mean squared displacement of the linearized output is
\[
  \frac{\E\|\mathcal J^\top\delta s\|_2^2}{D^2}
  =\frac{\operatorname{tr}(\mathcal J^\top C_s \mathcal J)}{D^2}.
\]
At fixed marginals, subtracting the independent result removes the diagonal terms. Each pair $j<k$ contributes $2a_j a_k [C_s]_{jk}\langle v_j-o,v_k-o\rangle/D^2$ to the difference. We compute $C_s$ as in Appendix~\ref{app:single} and average as in Figure~\ref{fig:attention}. The square root of the mean above is 2.23\% for joint and 1.53\% for independent draws. The nearest and farthest quarters of pairs contribute 95.3\% and $-5.0\%$ of the net increase in the mean square. These are signed sums divided by the aggregate difference.

\clearpage
\section{Data and training protocol}
\label{app:data}
\paragraph{Tasks and splits.}
The main study comprises 1,275 fits across 17 models, five tasks, three depths and five seeds. All windows have stride one. Target offsets are applied once, during data preparation. No window crosses a split, recorded gap or series boundary. We fit column means and population standard deviations on the training rows, using scale one on constants. We report errors in the units supplied by each source.

\begin{itemize}
\item \textbf{Debutanizer and SRU.} We use the process benchmarks studied by \citet{deb} and \citet{sru}. The distributed series \citep{processdata} provide seven and five inputs. We predict bottom butane content and the first SRU output, labeled H$_2$S in the prepared data. The splits occur at $\lfloor0.6n\rfloor$ and $\lfloor0.8n\rfloor$. The physical sampling intervals and the range used for upstream scaling are unavailable. That scaling could include evaluation extrema.
\item \textbf{IndPenSim} \citep{indpensim}. We retain every second observation of each fermentation batch, giving a 24-minute interval. The 21 online process channels exclude the batch clock, offline assays and Raman spectra. We predict current penicillin concentration in g/L. We train and validate on 60 and 15 normal batches and test on 25 other batches. The latter include 10 fault batches. We report a pooled score across test windows, which cannot establish performance on the fault subset alone.
\item \textbf{Energy} \citep{energy}. Indoor readings, lighting, appliance history and calendar features predict consumption in one ten-minute interval six steps ahead, in Wh. We split chronologically at 60\% and 80\% before aligning targets.
\item \textbf{Tiantan} \citep{air}. At one Beijing station, hourly pollutants, weather, time, station indicators and missingness masks predict PM$_{2.5}$ six hours ahead. Training ends before March 2015. Validation runs from March 2015 to February 2016 and testing starts in March 2016. The data use forward filling for up to six steps and training means for residual missing inputs, including means pooled across stations. Model scaling uses this station's training data.
\end{itemize}

\input{tables/sched}

\paragraph{Optimization.}
We use seeds 42--46 and AdamW with peak learning rate $10^{-3}$, weight decay 0.01, $(\beta_1,\beta_2)=(0.9,0.999)$, $\epsilon=10^{-8}$ and gradient norm clipping at 1. The epoch-wise cosine schedule has a one-epoch warm-up setting. Epochs one and two use the peak rate. Sparse GP parameters in KGPA, KGPA+mean, their learned GP controls and DKL use five times the backbone rate and zero weight decay. We train with automatic mixed precision on two data-parallel processes, one optimizer step per distributed batch. Validation uses a separate random stream. We retain the best validation checkpoint and reset patience for improvements exceeding $10^{-5}$ in normalized loss.

\paragraph{Backbone and initialization.}
The width-128 backbone uses an eight-head attention sublayer with a sigmoid channel gate, a width-344 SwiGLU sublayer and dropout 0.0005. For final normalized features $F$, readout is linear in $F_{S,:}+\mathrm{softmax}(Fq/\sqrt d)^\top F W_{\rm pool}$, with learned $q\in\R^d$ and zero-initialized $W_{\rm pool}\in\R^{d\times d}$. The GP has no positional rotation. Kernel variance starts at 0.1, length scale and variational standard deviations at 1, and inducing means at zero. For each layer we propagate 1,024 training windows without dropout or sampling, take 512 evenly spaced projected token activations and select 16 inducing locations greedily by farthest distance, starting with the maximum-norm activation.

\clearpage
\section{Per-depth errors and ablation settings}
\label{app:errors}
\input{tables/paired}
\input{tables/sampled}

\paragraph{Controls.}
KGPA fixes $u=0$ in Eq.~\eqref{eq:sample} and learns the projection, kernel parameters, inducing locations and inducing variances; KGPA+mean also learns $u$. GP mean only uses $\theta=B^\top u$ throughout, so its inducing standard deviations enter only through the regularizer. Fixed noise uses $\mathcal N(0,0.03I_S)$ in each channel. Independent GP uses the diagonal of Eq.~\eqref{eq:cov} and independent Gaussian draws for all positions. All corrections precede the key projection.

\clearpage
\begin{figure}[!ht]
\centering
\includegraphics[width=\linewidth]{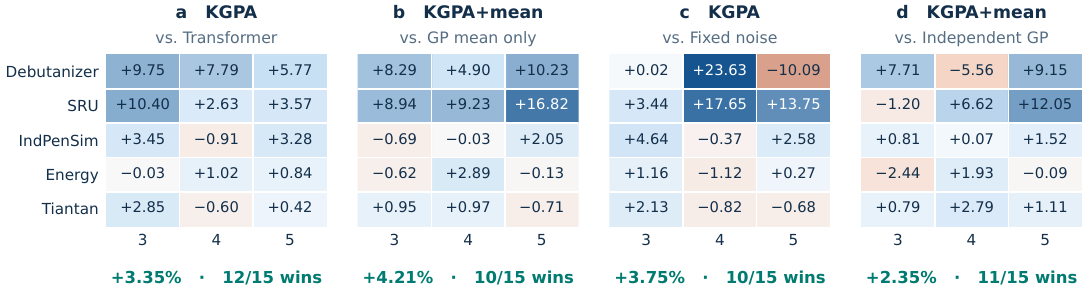}
\caption{\textbf{Paired ablations of the key perturbation.}
Panels a and c omit the mean correction. Panels b and d retain it. Each cell gives the first model's MSE reduction over the second at a matched depth. Blue favors the first model. Colors saturate at $\pm22\%$. Joint sampling lowers mean MSE in all four comparisons.}
\label{fig:paired}
\end{figure}

\paragraph{Choice of depth.}
At a common depth $L_d$ per task, the mean gain is $\frac15\sum_d G_{d,L_d}(m,b)$. Its minimum over the $3^5$ choices is $\frac15\sum_d\min_L G_{d,L}(m,b)$, and its maximum uses $\max_L$. These extrema describe sensitivity to depth using the test errors. For KGPA against the Transformer the range is $[1.37,5.49]\%$ with sampling and $[1.37,5.48]\%$ without it. For KGPA+mean it is $[-2.64,8.71]\%$ with sampling. When KGPA+mean and GP mean only both use deterministic inference, the former gains 2.34\% to 6.59\%.

Selecting each model's depth independently by validation MSE gives a different comparison (Table~\ref{tab:selection}). On Debutanizer, the selected three-layer KGPA loses to the five-layer Transformer despite winning at each common depth. This offsets its gains on the other four tasks.

\begin{table}[!ht]
\caption{\textbf{Validation-selected depths and test reductions.} Depth selection uses normalized validation MSE at the saved checkpoints. Each percentage uses the task's selected Transformer as its reference. The two variants happen to select the same depths.}
\label{tab:selection}
\centering\small
\begin{tabular*}{\linewidth}{@{\extracolsep{\fill}}lrrrrr@{}}
\toprule
&\multicolumn{3}{c}{Selected depth}&\multicolumn{2}{c}{MSE reduction (\%)}\\
\cmidrule(lr){2-4}\cmidrule(l){5-6}
Task & Transformer & KGPA & KGPA+mean & KGPA $\uparrow$ & KGPA+mean $\uparrow$\\
\midrule
Debutanizer & 5 & 3 & 3 & $-7.74$ & $+2.62$\\
SRU & 5 & 5 & 5 & $+3.57$ & $+17.49$\\
IndPenSim & 5 & 4 & 4 & $+0.41$ & $+0.77$\\
Energy & 5 & 5 & 5 & $+0.84$ & $+1.39$\\
Tiantan & 3 & 3 & 3 & $+2.85$ & $+3.04$\\
\midrule
Mean & & & & $-0.01$ & $+5.06$\\
\bottomrule
\end{tabular*}
\end{table}

\paragraph{Sensitivity to training randomness.}
Omitting each seed in turn, the mean MSE reduction for KGPA ranges from 2.24\% to 4.18\%. Its worst setting remains the most favorable among all 16 alternatives in each recalculation. Two recalculations retain a positive depth-averaged gain on every task.

We also enumerate the $5^5$ ordered resamples of seed indices with replacement, using the same indices across models and settings. Recomputing Eq.~\eqref{eq:gain} gives central 95\% ranges of $[0.43,5.50]\%$ and $[1.57,4.85]\%$ for KGPA and KGPA+mean over the backbone. For KGPA against Fixed noise the range is $[1.48,5.72]\%$. For KGPA+mean against GP mean only and Independent GP the ranges are $[1.85,6.11]\%$ and $[0.61,3.69]\%$. These percentiles are conditional on the tasks and splits. A common seed index need not give identical initial weights across architectures.

\clearpage
\section{Results across model families}
\label{app:models}
\input{tables/summary}
\input{tables/comparison}

\paragraph{Reading the reductions.}
A direct comparison uses each row's own error as its denominator in Eq.~\eqref{eq:gain}. Its average therefore need not equal a difference between two average reductions over the Transformer. In particular, KGPA and KGPA+mean win seven and eight MSE comparisons against one another. The wider Transformer has width 144 and 1.104 million parameters at four layers. KGPA and KGPA+mean lower MSE by 3.69\% and 3.58\% against it, while KGPA+mean has a slightly negative mean MAE reduction against this control.

\clearpage
\input{tables/mae}

\paragraph{Probabilistic regressors.}
MC Dropout uses dropout 0.1 during fitting and prediction. The Bayesian model draws Gaussian linear weights and biases, shared across a batch within each path. Deep Ensemble trains five members on individual squared errors with joint checkpoint selection. The Gaussian head uses negative log likelihood and predicts the conditional mean. The quantile head minimizes pinball loss at levels 0.025, 0.25, 0.5, 0.75 and 0.975 and reports the median. These two heads select checkpoints by their respective training losses on validation data. The other models use validation MSE. DKL draws independent GP marginals on the final normalized token features before attention pooling and linear readout. Stochastic models with Monte Carlo prediction use 64 paths at validation and test.

\paragraph{GP attention.}
SGPA combines a symmetric kernel with a decoupled sparse posterior. KEP-SVGP uses paired projections of a query--key kernel, a latent matrix shared across positions within a head, and a spectral penalty of weight one. CGPT couples query and key projections through a reference process. RFF-GPA uses paired sine and cosine features for conditional attention. Our SGPA, CGPT and RFF-GPA adaptations sample token marginals. The four models use width 128, absolute sinusoidal positions and the same final-token plus attention-pooling readout. The backbone uses rotary encoding. These comparisons measure complete regressors with different attention operators and positional encodings.

\subsection*{Distributional scoring}
For a scalar observation $y$ and independent draws $Y,Y'$ from the predictive distribution, the continuous ranked probability score is $\E|Y-y|-\tfrac12\E|Y-Y'|$. The Monte Carlo estimate uses distinct pairs for the second term. The five-member ensemble defines a discrete distribution with equal mass at each member, so we average over all 25 ordered pairs. The Gaussian head uses the analytic score, and the quantile head uses piecewise linear interpolation of its inverse distribution function with constant tails. A deterministic point mass gives MAE. The GP scores describe latent regression draws without an observation noise model. They do not establish calibrated intervals for observed targets.

\clearpage
\begin{figure}[!ht]
\centering
\includegraphics[width=\linewidth]{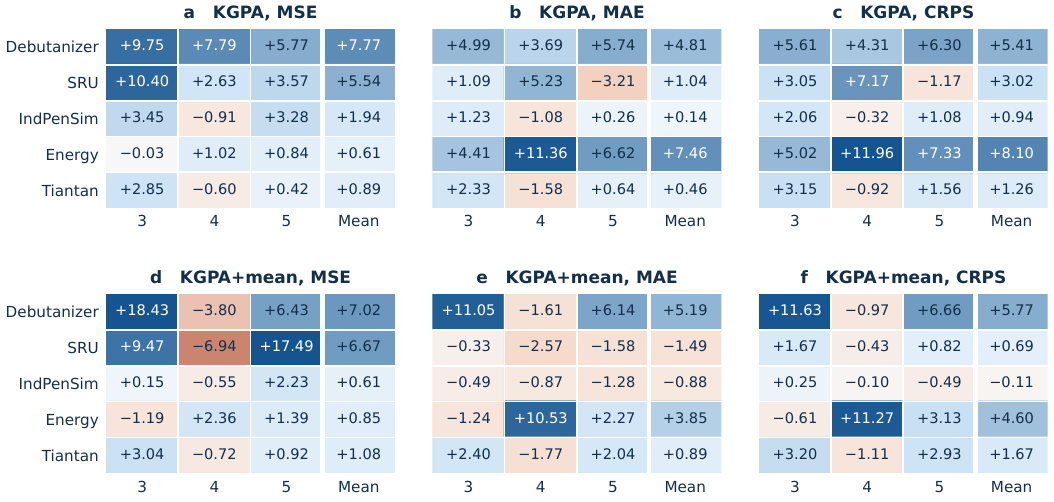}
\caption{\textbf{Test loss by task and depth.}
Entries are percentage reductions over the Transformer. The final column averages the three depth-specific reductions. Blue indicates lower loss, with colors saturated at $\pm12\%$. For the GP models, CRPS scores latent function draws. For the deterministic Transformer it equals MAE.}
\label{fig:taskdepth}
\end{figure}

\begin{table}[!ht]
\caption{\textbf{Comparison across 17 regressors.} Ranks and reductions over the Transformer average the 15 task--depth pairs. The last three columns count tasks with lower loss after averaging reductions over depths. Bold marks the best value in each column. Ensemble denotes Deep Ensemble.}
\label{tab:rankings}
\centering
\includegraphics[width=\linewidth]{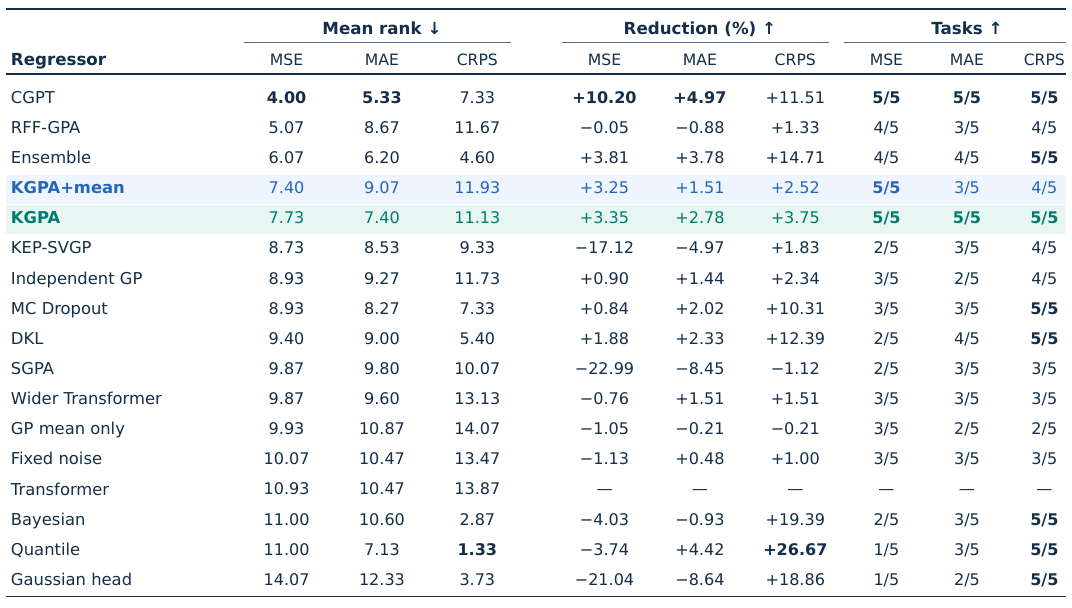}
\end{table}

\paragraph{Metric dependence.}
Only KGPA and CGPT lower all three losses on each task after averaging reductions over depths. This does not imply high CRPS rank. The quantile head ranks first for CRPS and third for MAE, but ties for fifteenth in MSE rank. KGPA+mean improves average MSE more than MAE and ranks thirteenth for CRPS. The SRU and IndPenSim panels illustrate how MSE can improve even when MAE rises.

\clearpage
Across the 15 settings, KGPA has the smallest sample standard deviation of the reductions in all three losses, at 3.61, 3.76 and 3.61 percentage points for MSE, MAE and CRPS, respectively. The largest observed increase in MAE is 3.21\% for KGPA and 2.57\% for KGPA+mean (Figure~\ref{fig:downside}).

\section{Training cost and window length}
\label{app:seq}
\paragraph{Timing the training step.}
We load the selected checkpoints on the original pair of NVIDIA GeForce RTX 3090 GPUs, one process per device, using PyTorch 2.13.0 and CUDA 12.9. Each model uses its own training objective, precision and batch settings. We retain the original data loader and training loop, omitting validation, testing and checkpoint writes. Setting the learning rate of every AdamW parameter group to zero keeps the fitted weights fixed while executing the optimizer kernels. After timing, we verify exact equality of every parameter to its value in the checkpoint.

After eight warm-up steps we synchronize the workers and devices, then time 20 successive batches from a fresh training permutation. We synchronize the devices again before reading the clocks. We divide the longer elapsed time by 20. This includes batch loading and transfer, forward and backward passes, gradient synchronization, clipping and AdamW. Setup and the parameter check lie outside the interval. Models use matched batches within each comparison and run in randomized order.

\begin{table}[!ht]
\caption{\textbf{Training steps at fixed weights, $S=32$.} Step is the median time per batch in milliseconds. Ratios pair checkpoints by task, depth and seed. The last three columns give quartiles and the median relative to KGPA. Each column summarizes the 75 pairs directly.}
\label{tab:replay}
\centering\small\setlength{\tabcolsep}{3pt}
\begin{tabular*}{\linewidth}{@{\extracolsep{\fill}}lrrrrr@{}}
\toprule
& & vs.\ Transformer & \multicolumn{3}{c}{vs.\ KGPA} \\
\cmidrule(lr){3-3}\cmidrule(lr){4-6}
Regressor & Step (ms) & Median & Q1 & Median & Q3 \\
\midrule
Transformer & 25.84 & 1.00 & 0.50 & 0.51 & 0.52 \\
KGPA & 49.96 & 1.96 & 1.00 & 1.00 & 1.00 \\
KGPA+mean & 50.53 & 1.98 & 1.00 & 1.01 & 1.03 \\
GP mean only & 45.00 & 1.77 & 0.88 & 0.91 & 0.93 \\
Deep Ensemble & 99.41 & 3.95 & 1.97 & 2.01 & 2.06 \\
CGPT & 62.58 & 2.44 & 1.22 & 1.25 & 1.28 \\
RFF-GPA & 35.24 & 1.37 & 0.68 & 0.70 & 0.72 \\
\bottomrule
\end{tabular*}
\end{table}

To relate cost to accuracy, we first find the settings where a competitor has lower five-seed mean MSE than KGPA. We then compare the median of the five paired step ratios within each setting. CGPT and Deep Ensemble take longer in all 12 and 10 such settings, respectively. RFF-GPA takes less time in all 12. With KGPA+mean as reference the corresponding counts are 11, 9 and 10, with the same directions. Supplementary Data S3 gives both workers' timings.

\paragraph{Window length.}
We use two-layer checkpoints from an independent study on Energy and Tiantan. Each model uses seed 42, width 128, eight heads, a global batch of 64 and four epochs. We time each of the 56 checkpoints three times, varying execution order across repetitions. Supplementary Data S2 lists the original settings and S3 gives the measurements. The common eligibility requirement of 256 observations applies only to validation and test endpoints. There are 3,686 test endpoints for Energy and 8,362 for Tiantan, with identical ordered targets across lengths. Training uses all eligible windows at each length.

The causal implementations of CGPT and RFF-GPA perform two and one $S\times S$ Cholesky factorizations, respectively, per window and head, with triangular solves restricted to the appropriate prefixes. KGPA+mean factors one $16\times16$ matrix per block, shared across the batch, just as in KGPA. Its attention still costs $O(S^2)$ at fixed width. Table~\ref{tab:length} gives measured times for these implementations.

\clearpage
\input{tables/length}

\paragraph{Elapsed time in the original runs.}
The training histories record intervals ending after validation and, when validation improves, a checkpoint write. We sum the intervals through early stopping and exclude final testing. KGPA averages 64 validation predictions per window every 22--64 optimizer steps. Dividing the elapsed time by the step count therefore includes substantial work outside the training step. The two measures use different runs. Their difference is not a direct measurement of validation time.

\input{tables/efficiency}

For KGPA the median ratio to the Transformer falls from $3.00\times$ for the amortized measure to $1.96\times$ for the isolated training step ($2.98\times$ to $1.98\times$ for KGPA+mean). Separating these costs reverses the ordering relative to RFF-GPA at length 32: the latter takes $1.28\times$ as long per update as KGPA in the original histories and $0.70\times$ as long in the timed training loop.

The number of optimizer steps depends on the validation trajectory and the stopping rule. CGPT, RFF-GPA and Deep Ensemble take a median $2.03\times$, $1.28\times$ and $1.34\times$ as long as KGPA to reach stopping. Among the 34 task--depth comparisons where these models achieve lower MSE than KGPA, the median total time exceeds KGPA's in 32. The exceptions are RFF-GPA at three and four layers on IndPenSim, where the median ratio of update counts is 0.43 at both depths.

\clearpage
\section{Checkpoint diagnostics and deterministic prediction}
\label{app:single}
At the selected checkpoints we disable dropout and set $\theta=B^\top u$ in every channel. This retains the learned mean in KGPA+mean. In KGPA, removing the GP gives the same key input $X$. We checked that both computations agree on 64 validation windows per checkpoint to absolute and relative tolerances of $2\times10^{-5}$ in single precision. Test errors use the conditional-mean pass.

\input{tables/deterministic}

\paragraph{Paired changes.}
The median of $100\,|\mathrm{MSE}_{\rm det}/\mathrm{MSE}_{64}-1|$ is 0.0170\% for KGPA and 0.0165\% for KGPA+mean. The maxima are 0.244\% and 0.231\%. The sign of the MSE difference from the Transformer is preserved in 149 of 150 individual fits and in all 30 five-seed comparisons.

\paragraph{Measuring changes to attention.}
At each KGPA checkpoint we take 64 evenly spaced validation windows including both endpoints. We fix each block's normalized input along the deterministic path. For the last query of each head we compute the ordinary row $a$ and 16 rows $a'$ using joint GP draws. We repeat with the diagonal of Eq.~\eqref{eq:cov}, preserving the marginals. All keys undergo the same projection and rotation.

Figure~\ref{fig:attention} reports $\tau$, $I=\mathbf{1}\{\arg\max_j a'_j\ne\arg\max_j a_j\}$ and $\|o'-o\|_2/D$ from Eq.~\eqref{eq:transfer}. We compute $D$ separately for each head and window from its 32 values before gating. We average over draws, windows, heads and layers, then equally over checkpoints. Write $\langle\cdot\rangle$ for this average. For the gap between the largest two weights of $a$ or the normalized displacement, the mean of a statistic $x$ on a switch is $\langle xI\rangle/\langle I\rangle$. For an unchanged leader we replace $I$ by $1-I$.

\paragraph{Fitted kernel summaries.}
Most of the positional dependence in Figure~\ref{fig:fitted} is already present in the learned feature kernel $K_0=\Phi\Phi^\top$. In KGPA, conditioning on the inducing variables changes the covariance by a median of 0.68\% (Table~\ref{tab:fitted}), so the learned projection and kernel parameters give rise to substantial dependence even when the inducing scales remain close to their initial values.

Table~\ref{tab:fitted} uses the same window indices at all 150 checkpoints. In each block we divide the median distance over $64\times496$ pairs by $\ell$ and compute the root mean square of $s_{cj}-1$ over $128\times16$ entries. We average the relative Frobenius change over channels and windows within each block, then take the median across blocks. Panels a and b of Figure~\ref{fig:fitted} show channel one on SRU validation window 1,009 (one-based), depth four, seed 42. In panel c we average correlations over channels and 124 pairs in each distance group per window, then over windows. Blocks one to three each have 75 observations, block four has 50 and block five has 25.

\paragraph{Relative weight variation.}
For the final query $i$, write $\delta s_{ij}=\sum_c h_{jc}G(X)_{jc}$, where $h_{jc}$ includes key projection, rotation and the scaled query. Let $[C_s]_{jk}=\sum_c h_{jc}h_{kc}[\Sigma_c]_{jk}$. By Eq.~\eqref{eq:contrast}, the ratio of joint to independent log-ratio variances is $1-2[C_s]_{jk}/([C_s]_{jj}+[C_s]_{kk})$. We average these ratios over heads, pairs in each group, windows and blocks.

\begin{table}[!ht]
\caption{\textbf{Fitted perturbation distributions.} Median [quartiles] across 300 blocks per variant. The last row measures how much conditioning changes the feature kernel $K_0=\Phi\Phi^\top$.}
\label{tab:fitted}
\centering\small
\begin{tabular*}{\linewidth}{@{\extracolsep{\fill}}lrr@{}}
\toprule
Block statistic & KGPA & KGPA+mean\\
\midrule
Kernel variance $\alpha$ & 0.093 [0.080, 0.099] & 0.092 [0.079, 0.099]\\
Length scale $\ell$ & 0.996 [0.966, 1.031] & 0.998 [0.973, 1.034]\\
Median distance$/\ell$ & 2.62 [1.77, 3.61] & 2.65 [1.79, 3.59]\\
RMS$(s-1)$ & 0.032 [0.026, 0.061] & 0.030 [0.026, 0.062]\\
$\|\Sigma_c-K_0\|_F/\|K_0\|_F$ (\%) & 0.68 [0.51, 0.99] & 0.67 [0.51, 0.96]\\
\bottomrule
\end{tabular*}
\end{table}

%% file: tables/sched.tex
\begin{table}[!ht]
\caption{\textbf{Training schedule for the main experiment.} Batch is the global batch size. Steps count optimizer updates per epoch. We validate once per epoch and measure patience in validation checks.}
\label{tab:sched}
\centering\small\setlength{\tabcolsep}{4pt}
\begin{tabular*}{\linewidth}{@{\extracolsep{\fill}}lrrrrr@{}}
\toprule
Task & Train windows & Batch & Steps & Epoch cap & Patience \\
\midrule
Debutanizer & 1,405 & 64 & 22 & 40 & 4 \\
SRU & 6,017 & 128 & 48 & 40 & 4 \\
IndPenSim & 32,056 & 512 & 63 & 40 & 4 \\
Energy & 11,804 & 256 & 47 & 40 & 4 \\
Tiantan & 16,368 & 256 & 64 & 40 & 4 \\
\bottomrule
\end{tabular*}
\end{table}

%% file: tables/paired.tex
\begin{table}[!ht]
\caption{\textbf{Test errors by depth.} Each entry is the mean $\pm$ sample standard deviation over five seeds. MSE follows the scaling in Table~\ref{tab:benchmark}. We scale Debutanizer and SRU MAE by $10^2$ and $10^3$, respectively. Bold marks the smaller mean in each pair. KGPA averages 64 predictions per window.}
\label{tab:paired}
\centering\footnotesize\setlength{\tabcolsep}{3pt}
\begin{tabular*}{\linewidth}{@{\extracolsep{\fill}}lcrrrr@{}}
\toprule
& & \multicolumn{2}{c}{MSE $\downarrow$} & \multicolumn{2}{c}{MAE $\downarrow$} \\
\cmidrule(lr){3-4}\cmidrule(l){5-6}
Task & $L$ & Transformer & KGPA & Transformer & KGPA \\
\midrule
Debutanizer & 3 & $21.16\,\pm\,2.92$ & $\mathbf{19.09}\,\pm\,1.09$ & $12.27\,\pm\,0.88$ & $\mathbf{11.65}\,\pm\,0.45$ \\
 & 4 & $18.44\,\pm\,0.87$ & $\mathbf{17.00}\,\pm\,1.65$ & $11.06\,\pm\,0.36$ & $\mathbf{10.65}\,\pm\,0.39$ \\
 & 5 & $17.72\,\pm\,2.22$ & $\mathbf{16.70}\,\pm\,2.62$ & $10.99\,\pm\,0.68$ & $\mathbf{10.36}\,\pm\,0.80$ \\
\addlinespace[2pt]
SRU & 3 & $11.94\,\pm\,2.28$ & $\mathbf{10.70}\,\pm\,0.76$ & $18.41\,\pm\,1.87$ & $\mathbf{18.21}\,\pm\,1.70$ \\
 & 4 & $9.80\,\pm\,0.99$ & $\mathbf{9.55}\,\pm\,1.17$ & $18.10\,\pm\,2.14$ & $\mathbf{17.15}\,\pm\,0.51$ \\
 & 5 & $11.36\,\pm\,1.87$ & $\mathbf{10.95}\,\pm\,1.64$ & $\mathbf{17.61}\,\pm\,1.30$ & $18.18\,\pm\,1.84$ \\
\addlinespace[2pt]
IndPenSim & 3 & $9.995\,\pm\,0.819$ & $\mathbf{9.650}\,\pm\,0.494$ & $2.092\,\pm\,0.059$ & $\mathbf{2.066}\,\pm\,0.053$ \\
 & 4 & $\mathbf{10.014}\,\pm\,0.730$ & $10.105\,\pm\,0.604$ & $\mathbf{2.088}\,\pm\,0.016$ & $2.110\,\pm\,0.055$ \\
 & 5 & $10.147\,\pm\,0.449$ & $\mathbf{9.814}\,\pm\,0.550$ & $2.099\,\pm\,0.045$ & $\mathbf{2.093}\,\pm\,0.078$ \\
\addlinespace[2pt]
Energy & 3 & $\mathbf{6929}\,\pm\,422$ & $6931\,\pm\,153$ & $51.41\,\pm\,7.25$ & $\mathbf{49.14}\,\pm\,5.85$ \\
 & 4 & $6906\,\pm\,244$ & $\mathbf{6836}\,\pm\,197$ & $48.90\,\pm\,6.98$ & $\mathbf{43.34}\,\pm\,4.39$ \\
 & 5 & $6829\,\pm\,155$ & $\mathbf{6772}\,\pm\,156$ & $47.06\,\pm\,6.31$ & $\mathbf{43.95}\,\pm\,3.36$ \\
\addlinespace[2pt]
Tiantan & 3 & $2776\,\pm\,71$ & $\mathbf{2697}\,\pm\,83$ & $34.60\,\pm\,1.16$ & $\mathbf{33.79}\,\pm\,0.99$ \\
 & 4 & $\mathbf{2729}\,\pm\,106$ & $2746\,\pm\,17$ & $\mathbf{33.64}\,\pm\,0.74$ & $34.17\,\pm\,0.60$ \\
 & 5 & $2833\,\pm\,124$ & $\mathbf{2822}\,\pm\,91$ & $34.24\,\pm\,0.23$ & $\mathbf{34.02}\,\pm\,0.33$ \\
\bottomrule
\end{tabular*}
\end{table}

%% file: tables/sampled.tex
\begin{table}[!ht]
\caption{\textbf{Test MSE of the four ablations.} Units and summaries follow Table~\ref{tab:paired}. GP mean only is deterministic. Each of the other variants averages 64 predictions per window.}
\label{tab:sampled}
\centering\footnotesize\setlength{\tabcolsep}{3pt}
\begin{tabular*}{\linewidth}{@{\extracolsep{\fill}}lcrrrr@{}}
\toprule
Task & $L$ & KGPA+mean $\downarrow$ & GP mean only $\downarrow$ & Fixed noise $\downarrow$ & Independent GP $\downarrow$ \\
\midrule
Debutanizer & 3 & $17.26\,\pm\,2.21$ & $18.82\,\pm\,3.38$ & $19.10\,\pm\,1.60$ & $18.70\,\pm\,3.40$ \\
 & 4 & $19.14\,\pm\,1.83$ & $20.12\,\pm\,4.69$ & $22.26\,\pm\,3.32$ & $18.13\,\pm\,2.24$ \\
 & 5 & $16.58\,\pm\,2.28$ & $18.47\,\pm\,2.33$ & $15.17\,\pm\,1.98$ & $18.25\,\pm\,1.74$ \\
\addlinespace[2pt]
SRU & 3 & $10.81\,\pm\,1.89$ & $11.87\,\pm\,1.47$ & $11.08\,\pm\,0.89$ & $10.68\,\pm\,1.86$ \\
 & 4 & $10.48\,\pm\,2.26$ & $11.55\,\pm\,1.63$ & $11.59\,\pm\,3.23$ & $11.23\,\pm\,2.13$ \\
 & 5 & $9.37\,\pm\,0.83$ & $11.27\,\pm\,1.11$ & $12.70\,\pm\,2.55$ & $10.66\,\pm\,1.38$ \\
\addlinespace[2pt]
IndPenSim & 3 & $9.979\,\pm\,0.434$ & $9.910\,\pm\,0.411$ & $10.120\,\pm\,0.771$ & $10.061\,\pm\,0.356$ \\
 & 4 & $10.068\,\pm\,0.556$ & $10.065\,\pm\,0.570$ & $10.068\,\pm\,0.227$ & $10.075\,\pm\,0.635$ \\
 & 5 & $9.921\,\pm\,0.564$ & $10.129\,\pm\,0.728$ & $10.074\,\pm\,0.383$ & $10.074\,\pm\,0.567$ \\
\addlinespace[2pt]
Energy & 3 & $7011\,\pm\,377$ & $6969\,\pm\,196$ & $7012\,\pm\,386$ & $6845\,\pm\,135$ \\
 & 4 & $6743\,\pm\,169$ & $6944\,\pm\,215$ & $6760\,\pm\,142$ & $6876\,\pm\,150$ \\
 & 5 & $6734\,\pm\,236$ & $6725\,\pm\,162$ & $6790\,\pm\,101$ & $6727\,\pm\,178$ \\
\addlinespace[2pt]
Tiantan & 3 & $2692\,\pm\,84$ & $2718\,\pm\,78$ & $2756\,\pm\,108$ & $2713\,\pm\,64$ \\
 & 4 & $2749\,\pm\,19$ & $2776\,\pm\,64$ & $2723\,\pm\,69$ & $2828\,\pm\,146$ \\
 & 5 & $2807\,\pm\,116$ & $2788\,\pm\,89$ & $2803\,\pm\,67$ & $2839\,\pm\,195$ \\
\bottomrule
\end{tabular*}
\end{table}

%% file: tables/summary.tex
\begin{table}[!ht]
\caption{\textbf{Direct comparisons against each regressor.} We compute reductions at each depth using the row model as the denominator, so reversing a comparison changes its scale. Wins count settings in which the column model has lower error. Parameters are median counts in millions at four layers.}
\label{tab:summary}
\centering\footnotesize\setlength{\tabcolsep}{1.8pt}
\begin{tabular*}{\linewidth}{@{\extracolsep{\fill}}lrrrrrrrrr@{}}
\toprule
& & \multicolumn{4}{c}{KGPA} & \multicolumn{4}{c}{KGPA+mean} \\
\cmidrule(lr){3-6}\cmidrule(l){7-10}
Reference & Params $\downarrow$ & MSE (\%) $\uparrow$ & Wins $\uparrow$ & MAE (\%) $\uparrow$ & Wins $\uparrow$ & MSE (\%) $\uparrow$ & Wins $\uparrow$ & MAE (\%) $\uparrow$ & Wins $\uparrow$ \\
\midrule
Transformer & 0.877 & $+3.35$ & 12/15 & $+2.78$ & 12/15 & $+3.25$ & 10/15 & $+1.51$ & 6/15 \\
KGPA & 0.894 & -- & -- & -- & -- & $-0.10$ & 8/15 & $-1.34$ & 6/15 \\
KGPA+mean & 0.902 & $-0.30$ & 7/15 & $+1.20$ & 9/15 & -- & -- & -- & -- \\
\midrule
GP mean only & 0.902 & $+4.07$ & 11/15 & $+2.92$ & 11/15 & $+4.21$ & 10/15 & $+1.65$ & 10/15 \\
Fixed noise & 0.877 & $+3.75$ & 10/15 & $+2.18$ & 11/15 & $+3.85$ & 11/15 & $+0.96$ & 11/15 \\
Independent GP & 0.902 & $+2.25$ & 9/15 & $+1.23$ & 11/15 & $+2.35$ & 11/15 & $-0.08$ & 8/15 \\
Wider Transformer & 1.104 & $+3.69$ & 10/15 & $+1.14$ & 9/15 & $+3.58$ & 9/15 & $-0.16$ & 9/15 \\
\midrule
MC Dropout & 0.877 & $+2.10$ & 8/15 & $+0.69$ & 9/15 & $+1.92$ & 11/15 & $-0.60$ & 6/15 \\
Bayesian & 1.752 & $+5.82$ & 11/15 & $+2.95$ & 9/15 & $+5.76$ & 12/15 & $+1.68$ & 9/15 \\
Deep Ensemble & 4.383 & $-1.18$ & 5/15 & $-1.28$ & 5/15 & $-1.12$ & 6/15 & $-2.64$ & 5/15 \\
Gaussian head & 0.877 & $+17.52$ & 13/15 & $+9.29$ & 11/15 & $+17.53$ & 13/15 & $+8.04$ & 10/15 \\
Quantile & 0.877 & $+6.18$ & 11/15 & $-2.61$ & 8/15 & $+6.15$ & 9/15 & $-4.08$ & 6/15 \\
DKL & 0.883 & $+1.00$ & 10/15 & $+0.34$ & 9/15 & $+1.15$ & 9/15 & $-0.90$ & 7/15 \\
\midrule
CGPT & 0.942 & $-8.96$ & 3/15 & $-2.75$ & 5/15 & $-8.74$ & 4/15 & $-4.02$ & 3/15 \\
RFF-GPA & 0.811 & $-0.06$ & 3/15 & $+3.00$ & 10/15 & $-0.09$ & 5/15 & $+1.72$ & 7/15 \\
SGPA & 1.024 & $+11.79$ & 8/15 & $+7.84$ & 7/15 & $+11.96$ & 9/15 & $+6.80$ & 8/15 \\
KEP-SVGP & 0.844 & $+8.25$ & 8/15 & $+5.03$ & 8/15 & $+8.02$ & 7/15 & $+3.92$ & 8/15 \\
\bottomrule
\end{tabular*}
\end{table}

%% file: tables/comparison.tex
\begin{table}[!ht]
\caption{\textbf{Mean squared error across 17 regressors.} Each task column averages test MSE over five seeds and three depths in the units of Table~\ref{tab:paired}. Ranks average the 15 settings using unrounded seed means. Bold marks the lowest entry in each column.}
\label{tab:comparison}
\centering\footnotesize\setlength{\tabcolsep}{3pt}
\begin{tabular*}{\linewidth}{@{\extracolsep{\fill}}lrrrrrr@{}}
\toprule
Regressor & Debutanizer $\downarrow$ & SRU $\downarrow$ & IndPenSim $\downarrow$ & Energy $\downarrow$ & Tiantan $\downarrow$ & Rank $\downarrow$ \\
\midrule
Transformer & 19.11 & 11.03 & 10.052 & 6888 & 2780 & 10.93 \\
KGPA & 17.60 & 10.40 & 9.856 & 6846 & 2755 & 7.73 \\
KGPA+mean & 17.66 & 10.22 & 9.989 & 6829 & 2749 & 7.40 \\
\midrule
GP mean only & 19.14 & 11.56 & 10.035 & 6879 & 2760 & 9.93 \\
Fixed noise & 18.84 & 11.79 & 10.087 & 6854 & 2760 & 10.07 \\
Independent GP & 18.36 & 10.85 & 10.070 & 6816 & 2793 & 8.93 \\
Wider Transformer & 18.92 & 11.64 & 9.870 & 6857 & 2789 & 9.87 \\
\midrule
MC Dropout & 17.05 & 12.03 & 9.880 & 6811 & 2783 & 8.93 \\
Bayesian & 16.49 & 12.43 & 12.189 & 6802 & 2786 & 11.00 \\
Deep Ensemble & 19.84 & \textbf{9.39} & 9.704 & 6767 & 2662 & 6.07 \\
Gaussian head & 28.46 & 14.57 & 12.371 & 7030 & 2724 & 14.07 \\
Quantile & 19.62 & 11.92 & 10.093 & 7664 & 2645 & 11.00 \\
DKL & 16.80 & 11.07 & 10.246 & 6840 & 2786 & 9.40 \\
\midrule
CGPT & \textbf{14.61} & 9.78 & 9.339 & 6773 & 2541 & \textbf{4.00} \\
RFF-GPA & 26.25 & 9.71 & \textbf{8.778} & \textbf{6697} & 2481 & 5.07 \\
SGPA & 24.66 & 22.32 & 8.841 & 6927 & 2515 & 9.87 \\
KEP-SVGP & 19.82 & 22.44 & 8.781 & 6952 & \textbf{2461} & 8.73 \\
\bottomrule
\end{tabular*}
\end{table}

%% file: tables/mae.tex
\begin{table}[!ht]
\caption{\textbf{Mean absolute error across 17 regressors.} Each task column averages test MAE over five seeds and three depths in the units of Table~\ref{tab:paired}. Ranks average the 15 settings using unrounded seed means. Bold marks the lowest entry in each column.}
\label{tab:mae}
\centering\footnotesize\setlength{\tabcolsep}{3pt}
\begin{tabular*}{\linewidth}{@{\extracolsep{\fill}}lrrrrrr@{}}
\toprule
Regressor & Debutanizer $\downarrow$ & SRU $\downarrow$ & IndPenSim $\downarrow$ & Energy $\downarrow$ & Tiantan $\downarrow$ & Rank $\downarrow$ \\
\midrule
Transformer & 11.44 & 18.04 & 2.093 & 49.12 & 34.16 & 10.47 \\
KGPA & 10.89 & 17.85 & 2.090 & 45.48 & 33.99 & 7.40 \\
KGPA+mean & 10.82 & 18.31 & 2.111 & 47.26 & 33.85 & 9.07 \\
\midrule
GP mean only & 11.45 & 18.81 & 2.106 & 47.16 & 34.07 & 10.87 \\
Fixed noise & 11.34 & 18.37 & 2.116 & 47.06 & 33.97 & 10.47 \\
Independent GP & 11.13 & 18.74 & 2.104 & 44.41 & 34.27 & 9.27 \\
Wider Transformer & 11.27 & 18.07 & 2.093 & 45.91 & 34.09 & 9.60 \\
\midrule
MC Dropout & 10.69 & 18.70 & 2.095 & 46.09 & 33.75 & 8.27 \\
Bayesian & 10.17 & 19.28 & 2.393 & 46.43 & 34.02 & 10.60 \\
Deep Ensemble & 11.64 & \textbf{16.68} & 2.060 & 45.24 & 32.77 & 6.20 \\
Gaussian head & 13.84 & 19.66 & 2.591 & 45.69 & 32.86 & 12.33 \\
Quantile & 11.42 & 18.39 & 2.164 & \textbf{38.35} & 32.27 & 7.13 \\
DKL & 10.52 & 17.84 & 2.110 & 47.41 & 34.14 & 9.00 \\
\midrule
CGPT & \textbf{10.00} & 17.92 & 2.086 & 45.97 & 32.36 & \textbf{5.33} \\
RFF-GPA & 13.04 & 18.56 & 2.041 & 47.12 & 32.02 & 8.67 \\
SGPA & 12.36 & 26.14 & 2.081 & 45.85 & 32.78 & 9.80 \\
KEP-SVGP & 10.63 & 25.57 & \textbf{2.036} & 49.16 & \textbf{31.65} & 8.53 \\
\bottomrule
\end{tabular*}
\end{table}

%% file: tables/length.tex
\begin{table}[!ht]
\caption{\textbf{Training time per step (ms) by window length.} Each entry averages Energy and Tiantan after taking the median of three timing runs per checkpoint. The last column compares the two-task means at $S=128$.}
\label{tab:length}
\centering\small\setlength{\tabcolsep}{3pt}
\begin{tabular*}{\linewidth}{@{\extracolsep{\fill}}lrrrrr@{}}
\toprule
Regressor & $S=16$ & $S=32$ & $S=64$ & $S=128$ & Relative to KGPA+mean \\
\midrule
Transformer & 17.73 & 17.74 & 16.25 & 18.43 & 0.61$\times$ \\
KGPA+mean & 29.87 & 29.25 & 30.62 & 30.12 & 1.00$\times$ \\
Deep Ensemble & 57.13 & 59.17 & 58.46 & 60.73 & 2.02$\times$ \\
CGPT & 35.66 & 35.61 & 40.63 & 123.81 & 4.11$\times$ \\
RFF-GPA & 21.67 & 20.92 & 22.70 & 50.25 & 1.67$\times$ \\
SGPA & 41.28 & 39.73 & 40.33 & 58.67 & 1.95$\times$ \\
KEP-SVGP & 20.40 & 20.12 & 20.31 & 21.76 & 0.72$\times$ \\
\bottomrule
\end{tabular*}
\end{table}

%% file: tables/efficiency.tex
\begin{table}[!ht]
\caption{\textbf{Elapsed time in the original fits, $S=32$.} Total measures time to stopping. Per update divides that time by the number of optimizer steps, including the cost of validation and checkpointing. Slower counts paired runs with a higher amortized cost than KGPA. Ratios use 75 pairs.}
\label{tab:efficiency}
\centering\footnotesize\setlength{\tabcolsep}{3pt}
\begin{tabular*}{\linewidth}{@{\extracolsep{\fill}}lrrrrrr@{}}
\toprule
& \multicolumn{3}{c}{Relative to Transformer} & \multicolumn{3}{c}{Relative to KGPA} \\
\cmidrule(lr){2-4}\cmidrule(l){5-7}
Regressor & Total $\downarrow$ & Q1--Q3 $\downarrow$ & Per update $\downarrow$ & Total $\downarrow$ & Per update $\downarrow$ & Slower $\downarrow$ \\
\midrule
Transformer & 1.00 & 1.00--1.00 & 1.00 & 0.31 & 0.33 & 0/75 \\
KGPA & 3.19 & 2.20--3.83 & 3.00 & 1.00 & 1.00 & -- \\
KGPA+mean & 3.13 & 2.21--3.55 & 2.98 & 1.00 & 1.00 & 35/75 \\
\midrule
GP mean only & 1.72 & 1.57--2.00 & 1.72 & 0.54 & 0.58 & 0/75 \\
Fixed noise & 1.79 & 1.40--1.97 & 1.72 & 0.57 & 0.57 & 0/75 \\
Independent GP & 3.11 & 2.14--3.39 & 2.91 & 0.97 & 0.97 & 14/75 \\
Wider Transformer & 0.99 & 0.80--1.18 & 1.04 & 0.32 & 0.35 & 0/75 \\
\midrule
MC Dropout & 1.58 & 1.15--1.92 & 1.62 & 0.54 & 0.54 & 0/75 \\
Bayesian & 8.46 & 5.87--10.65 & 7.72 & 2.98 & 2.97 & 75/75 \\
Deep Ensemble & 4.03 & 3.67--5.25 & 3.91 & 1.34 & 1.31 & 75/75 \\
Gaussian head & 0.73 & 0.58--1.07 & 1.05 & 0.27 & 0.37 & 0/75 \\
Quantile & 0.86 & 0.65--1.09 & 1.08 & 0.30 & 0.37 & 0/75 \\
DKL & 1.83 & 1.30--2.15 & 1.82 & 0.61 & 0.62 & 0/75 \\
\midrule
CGPT & 5.89 & 4.03--9.19 & 6.27 & 2.03 & 2.12 & 75/75 \\
RFF-GPA & 3.53 & 2.16--5.21 & 3.80 & 1.28 & 1.28 & 60/75 \\
SGPA & 6.04 & 3.84--10.72 & 7.95 & 2.33 & 2.69 & 75/75 \\
KEP-SVGP & 1.99 & 1.01--3.63 & 2.25 & 0.72 & 0.75 & 0/75 \\
\bottomrule
\end{tabular*}
\end{table}

%% file: tables/deterministic.tex
\begin{table}[!ht]
\caption{\textbf{Test error with deterministic prediction.} We replace every GP draw by its conditional mean at the same checkpoints as in Tables~\ref{tab:paired} and~\ref{tab:sampled}. For KGPA this removes the GP. Entries show the mean $\pm$ sample standard deviation across five seeds in the units of Table~\ref{tab:paired}.}
\label{tab:single}
\centering\footnotesize\setlength{\tabcolsep}{3pt}
\begin{tabular*}{\linewidth}{@{\extracolsep{\fill}}lcrrrr@{}}
\toprule
& & \multicolumn{2}{c}{MSE $\downarrow$} & \multicolumn{2}{c}{MAE $\downarrow$} \\
\cmidrule(lr){3-4}\cmidrule(l){5-6}
Task & $L$ & KGPA & KGPA+mean & KGPA & KGPA+mean \\
\midrule
Debutanizer & 3 & $19.10\,\pm\,1.09$ & $17.26\,\pm\,2.21$ & $11.66\,\pm\,0.45$ & $10.91\,\pm\,1.05$ \\
 & 4 & $17.00\,\pm\,1.65$ & $19.14\,\pm\,1.84$ & $10.65\,\pm\,0.39$ & $11.24\,\pm\,0.57$ \\
 & 5 & $16.70\,\pm\,2.62$ & $16.58\,\pm\,2.28$ & $10.36\,\pm\,0.80$ & $10.31\,\pm\,1.08$ \\
\addlinespace[2pt]
SRU & 3 & $10.69\,\pm\,0.75$ & $10.81\,\pm\,1.89$ & $18.22\,\pm\,1.69$ & $18.49\,\pm\,2.45$ \\
 & 4 & $9.54\,\pm\,1.17$ & $10.48\,\pm\,2.26$ & $17.16\,\pm\,0.53$ & $18.57\,\pm\,2.82$ \\
 & 5 & $10.95\,\pm\,1.64$ & $9.37\,\pm\,0.82$ & $18.18\,\pm\,1.84$ & $17.90\,\pm\,1.01$ \\
\addlinespace[2pt]
IndPenSim & 3 & $9.651\,\pm\,0.493$ & $9.980\,\pm\,0.434$ & $2.066\,\pm\,0.053$ & $2.102\,\pm\,0.042$ \\
 & 4 & $10.106\,\pm\,0.605$ & $10.069\,\pm\,0.556$ & $2.111\,\pm\,0.055$ & $2.106\,\pm\,0.047$ \\
 & 5 & $9.816\,\pm\,0.550$ & $9.922\,\pm\,0.563$ & $2.093\,\pm\,0.078$ & $2.126\,\pm\,0.083$ \\
\addlinespace[2pt]
Energy & 3 & $6932\,\pm\,152$ & $7012\,\pm\,376$ & $49.14\,\pm\,5.85$ & $52.04\,\pm\,8.03$ \\
 & 4 & $6837\,\pm\,197$ & $6743\,\pm\,168$ & $43.34\,\pm\,4.39$ & $43.74\,\pm\,2.89$ \\
 & 5 & $6772\,\pm\,155$ & $6735\,\pm\,235$ & $43.95\,\pm\,3.35$ & $46.00\,\pm\,4.27$ \\
\addlinespace[2pt]
Tiantan & 3 & $2697\,\pm\,83$ & $2692\,\pm\,84$ & $33.79\,\pm\,0.99$ & $33.77\,\pm\,1.02$ \\
 & 4 & $2746\,\pm\,17$ & $2749\,\pm\,19$ & $34.17\,\pm\,0.60$ & $34.24\,\pm\,0.68$ \\
 & 5 & $2822\,\pm\,92$ & $2808\,\pm\,116$ & $34.02\,\pm\,0.33$ & $33.54\,\pm\,0.44$ \\
\bottomrule
\end{tabular*}
\end{table}

%% file: references.bib
@article{bishop,
 author={Bishop, Christopher M.}, title={Training with noise is equivalent to {Tikhonov} regularization},
 journal={Neural Computation}, volume={7}, number={1}, pages={108--116}, year={1995}}

@article{dropout,
 author={Srivastava, Nitish and Hinton, Geoffrey and Krizhevsky, Alex and Sutskever, Ilya and Salakhutdinov, Ruslan},
 title={Dropout: A simple way to prevent neural networks from overfitting}, journal={Journal of Machine Learning Research}, volume={15}, pages={1929--1958}, year={2014}}

@inproceedings{galrnn,
 author={Gal, Yarin and Ghahramani, Zoubin}, title={A theoretically grounded application of dropout in recurrent neural networks},
 booktitle={NeurIPS}, year={2016}}

@inproceedings{kingma,
 author={Kingma, Diederik P. and Salimans, Tim and Welling, Max}, title={Variational dropout and the local reparameterization trick},
 booktitle={NeurIPS}, year={2015}}

@inproceedings{rdrop,
 author={Liang, Xiaobo and Wu, Lijun and Li, Juntao and Wang, Yue and Meng, Qi and Qin, Tao and Chen, Wei and Zhang, Min and Liu, Tie-Yan},
 title={{R-Drop}: Regularized dropout for neural networks}, booktitle={NeurIPS}, year={2021}}

@inproceedings{titsias,
 author={Titsias, Michalis K.}, title={Variational learning of inducing variables in sparse {Gaussian} processes},
 booktitle={AISTATS}, pages={567--574}, year={2009}}

@inproceedings{hensman,
 author={Hensman, James and Fusi, Nicol\'{o} and Lawrence, Neil D.},
 title={{Gaussian} processes for big data}, booktitle={UAI}, year={2013}}

@inproceedings{dkl,
 author={Wilson, Andrew Gordon and Hu, Zhiting and Salakhutdinov, Ruslan and Xing, Eric P.},
 title={Deep kernel learning}, booktitle={AISTATS}, year={2016}}

@inproceedings{salimbeni,
 author={Salimbeni, Hugh and Deisenroth, Marc Peter}, title={Doubly stochastic variational inference for deep {Gaussian} processes}, booktitle={NeurIPS}, year={2017}}

@inproceedings{rahimi,
 author={Rahimi, Ali and Recht, Benjamin}, title={Random features for large-scale kernel machines},
 booktitle={NeurIPS}, year={2007}}

@inproceedings{wilson,
 author={Wilson, James T. and Borovitskiy, Viacheslav and Terenin, Alexander and Mostowsky, Peter and Deisenroth, Marc Peter},
 title={Efficiently sampling functions from {Gaussian} process posteriors}, booktitle={ICML}, year={2020}}

@inproceedings{sgpa,
 author={Chen, Wenlong and Li, Yingzhen}, title={Calibrating {Transformers} via sparse {Gaussian} processes},
 booktitle={ICLR}, year={2023}}

@inproceedings{kep,
 author={Chen, Yingyi and Tao, Qinghua and Tonin, Francesco and Suykens, Johan},
 title={Self-attention through kernel-eigen pair sparse variational {Gaussian} processes}, booktitle={ICML}, pages={7325--7345}, year={2024}}

@inproceedings{cgpt,
 author={Bui, Long Minh and Huu, Tho Tran and Dinh, Duy and Nguyen, Tan Minh and Hoang, Trong Nghia},
 title={Revisiting kernel attention with correlated {Gaussian} process representation}, booktitle={UAI}, pages={450--470}, year={2024}}

@article{rffgpa,
 author={Mahfoozi, Amir Mohammad and Yang, Zi and Li, Ying and Zhang, Michael Minyi},
 title={Random feature {Gaussian} process attention: Linear-time probabilistic attention with calibrated uncertainty},
 journal={arXiv:2610.08578}, year={2026}}

@inproceedings{vaswani,
 author={Vaswani, Ashish and Shazeer, Noam and Parmar, Niki and Uszkoreit, Jakob and Jones, Llion and Gomez, Aidan N. and Kaiser, {\L}ukasz and Polosukhin, Illia},
 title={Attention is all you need}, booktitle={NeurIPS}, year={2017}}

@article{rope,
 author={Su, Jianlin and Ahmed, Murtadha and Lu, Yu and Pan, Shengfeng and Bo, Wen and Liu, Yunfeng},
 title={{RoFormer}: Enhanced transformer with rotary position embedding}, journal={Neurocomputing}, volume={568}, pages={127063}, year={2024}}

@inproceedings{gal,
 author={Gal, Yarin and Ghahramani, Zoubin}, title={Dropout as a {Bayesian} approximation: Representing model uncertainty in deep learning},
 booktitle={ICML}, year={2016}}

@inproceedings{blundell,
 author={Blundell, Charles and Cornebise, Julien and Kavukcuoglu, Koray and Wierstra, Daan}, title={Weight uncertainty in neural network}, booktitle={ICML}, year={2015}}

@inproceedings{ensemble,
 author={Lakshminarayanan, Balaji and Pritzel, Alexander and Blundell, Charles}, title={Simple and scalable predictive uncertainty estimation using deep ensembles}, booktitle={NeurIPS}, year={2017}}

@misc{air,author={Chen, Song},title={Beijing Multi-Site Air Quality},howpublished={UCI Machine Learning Repository},doi={10.24432/C5RK5G},year={2017}}

@misc{energy,author={Candanedo, Luis},title={Appliances Energy Prediction},howpublished={UCI Machine Learning Repository},doi={10.24432/C5VC8G},year={2017}}

@article{deb,
 author={Fortuna, L. and Graziani, S. and Xibilia, M. G.}, title={Soft sensors for product quality monitoring in debutanizer distillation columns}, journal={Control Engineering Practice}, year={2005}, doi={10.1016/j.conengprac.2004.04.013}}

@inproceedings{sru,
 author={Fortuna, L. and Graziani, S. and Xibilia, M. G. and Napoli, G.},
 title={Comparing regressors selection methods for the soft sensor design of a sulfur recovery unit},
 booktitle={Mediterranean Conference on Control and Automation}, year={2006}, doi={10.1109/MED.2006.328855}}

@misc{processdata, author={{cmkxiyang}}, title={{DC-SRU} datasets sharing}, howpublished={Public data repository}, url={https://github.com/cmkxiyang/DC-SRU-datasets-sharing}, year={n.d.}}

@misc{indpensim,
 author={Goldrick, Stephen},
 title={Data for: Modern day monitoring and control challenges outlined on an industrial-scale benchmark fermentation process},
 howpublished={Mendeley Data, version 1. \url{https://doi.org/10.17632/pdnjz7zz5x.1}}, year={2019}, doi={10.17632/pdnjz7zz5x.1}}

@inproceedings{dropkey,
 author={Li, Bonan and Hu, Yinhan and Nie, Xuecheng and Han, Congying and Jiang, Xiangjian and Guo, Tiande and Liu, Luoqi},
 title={{DropKey} for vision transformer}, booktitle={CVPR}, pages={22700--22709}, year={2023}, doi={10.1109/CVPR52729.2023.02174}}

@inproceedings{fan,
 author={Fan, Xinjie and Zhang, Shujian and Chen, Bo and Zhou, Mingyuan},
 title={{Bayesian} attention modules},booktitle={NeurIPS},volume={33},pages={16362--16376},year={2020}}

@inproceedings{jain,
 author={Jain, Sarthak and Wallace, Byron C.},title={Attention is not explanation},
 booktitle={NAACL-HLT},pages={3543--3556},year={2019},doi={10.18653/v1/N19-1357}}

@inproceedings{brunner,
 author={Brunner, Gino and Liu, Yang and Pascual, Dami\'{a}n and Richter, Oliver and Ciaramita, Massimiliano and Wattenhofer, Roger},
 title={On identifiability in {Transformers}}, booktitle={ICLR}, year={2020}}

@inproceedings{tangent,
 author={Simard, Patrice and Victorri, Bernard and LeCun, Yann and Denker, John},
 title={Tangent Prop: A formalism for specifying selected invariances in an adaptive network},
 booktitle={NeurIPS}, pages={895--903}, year={1991}}

@article{vat,
 author={Miyato, Takeru and Maeda, Shin-ichi and Koyama, Masanori and Ishii, Shin},
 title={Virtual adversarial training: A regularization method for supervised and semi-supervised learning},
 journal={IEEE Transactions on Pattern Analysis and Machine Intelligence}, volume={41}, number={8}, pages={1979--1993}, year={2019}, doi={10.1109/TPAMI.2018.2858821}}

@inproceedings{manifold,
 author={Verma, Vikas and Lamb, Alex and Beckham, Christopher and Najafi, Amir and Mitliagkas, Ioannis and Lopez-Paz, David and Bengio, Yoshua},
 title={Manifold {Mixup}: Better representations by interpolating hidden states},booktitle={ICML},pages={6438--6447},year={2019}}

@inproceedings{camuto,
 author={Camuto, Alexander and Willetts, Matthew and {\c S}im{\c s}ekli, Umut and Roberts, Stephen J. and Holmes, Chris C.},
 title={Explicit regularisation in {Gaussian} noise injections},booktitle={NeurIPS},year={2020}}

@inproceedings{dropblock,
 author={Ghiasi, Golnaz and Lin, Tsung-Yi and Le, Quoc V.}, title={{DropBlock}: A regularization method for convolutional networks},
 booktitle={NeurIPS},year={2018}}

@inproceedings{relaxed,
 author={Lohrenz, Timo and M{\"o}ller, Bj{\"o}rn and Li, Zhengyang and Fingscheidt, Tim},
 title={Relaxed attention for {Transformer} models},booktitle={IJCNN},pages={1--10},year={2023},doi={10.1109/IJCNN54540.2023.10191643}}

@article{smc,
 author={Martin, Alice and Ollion, Charles and Strub, Florian and Le Corff, Sylvain and Pietquin, Olivier},
 title={The {Monte Carlo Transformer}: A stochastic self-attention model for sequence prediction},journal={arXiv:2007.08620},year={2020}}

@book{gpml, author={Rasmussen, Carl Edward and Williams, Christopher K. I.},
 title={{Gaussian} Processes for Machine Learning},publisher={MIT Press},year={2006}}
